\documentclass{article} %
\usepackage{iclr/iclr2027_conference,times}

\usepackage{amsmath,amsfonts,bm}

\def\eqref#1{equation~\ref{#1}}

\def\1{\bm{1}}

\DeclareMathAlphabet{\mathsfit}{\encodingdefault}{\sfdefault}{m}{sl}
\SetMathAlphabet{\mathsfit}{bold}{\encodingdefault}{\sfdefault}{bx}{n}

\usepackage{hyperref}
\usepackage{url}
\usepackage{booktabs}
\usepackage{graphicx}
\usepackage{amsmath}
\usepackage{amssymb}
\usepackage{multirow}
\usepackage{subcaption}
\usepackage{pifont}
\usepackage[most]{tcolorbox}
\usepackage{listings}
\usepackage{xcolor}
\usepackage{wrapfig}
\usepackage{tikz, pgfplots,siunitx}
\usepackage{enumitem}

\definecolor{oursc}{HTML}{5B5FE0}
\definecolor{wpc}{HTML}{8A8A8A}
\definecolor{emptyc}{HTML}{DADADA}
\newcommand{\succdots}[2]{%
  \tikz[baseline=-0.6ex]{\foreach \i in {1,...,5}{%
    \ifnum\i>#1 \fill[emptyc] (\i*0.19,0) circle (0.065);
    \else \fill[#2] (\i*0.19,0) circle (0.065); \fi}}}
\newcommand{\res}[2]{\succdots{#1}{#2}\,\,#1/5}
\newcommand{\claudelogo}{\raisebox{-0.35ex}{\includegraphics[height=2.1ex]{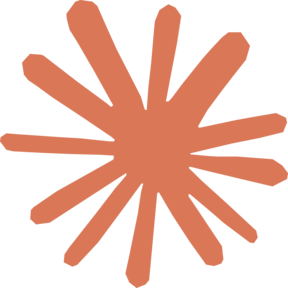}}}
\newcommand{\wpicon}{\tikz[baseline=-0.4ex,scale=0.14]{\fill[wpc] (0,0) circle (0.55); \fill[wpc] (-0.5,0.2)--(0.5,0.2)--(0,-1.1)--cycle; \fill[white] (0,0.05) circle (0.22);}}
\newcommand{\cmdicon}{\tikz[baseline=-0.4ex,scale=0.14]{\draw[oursc,line width=1pt,line cap=round] (-1,0) .. controls (-0.5,0.9) and (-0.1,0.9) .. (0,0) .. controls (0.1,-0.9) and (0.5,-0.9) .. (1,0);}}

\lstdefinestyle{agentprompt}{
  basicstyle=\ttfamily\scriptsize,
  columns=fullflexible,
  keepspaces=true,
  breaklines=true,
  breakindent=0pt,
  breakautoindent=false,
  showstringspaces=false,
  aboveskip=0.6\baselineskip,
  belowskip=0.4\baselineskip,
}
\newtcolorbox{agentpromptbox}[1]{
  enhanced,
  breakable,                          %
  pad at break*=1mm,                  %
  title after break={#1 \normalfont(continued)},
  center,
  beforeafter skip=0.8\baselineskip,  %
  width=0.92\linewidth,
  colback=gray!4,
  colframe=gray!55,
  boxrule=0.5pt,
  arc=2pt,
  left=8pt, right=8pt, top=7pt, bottom=7pt,
  fonttitle=\bfseries\small,
  coltitle=black,
  colbacktitle=gray!18,
  title={#1},
}

\title{Dynamism of a Trajectory: Encoding Coarse Intent into the Source of Flow-Matching Policies}

\makeatletter
\let\@oldmaketitle\@maketitle

\renewcommand{\@maketitle}{
    \@oldmaketitle

    \vspace{0ex}

    \centerline{\includegraphics[width=0.97\linewidth]{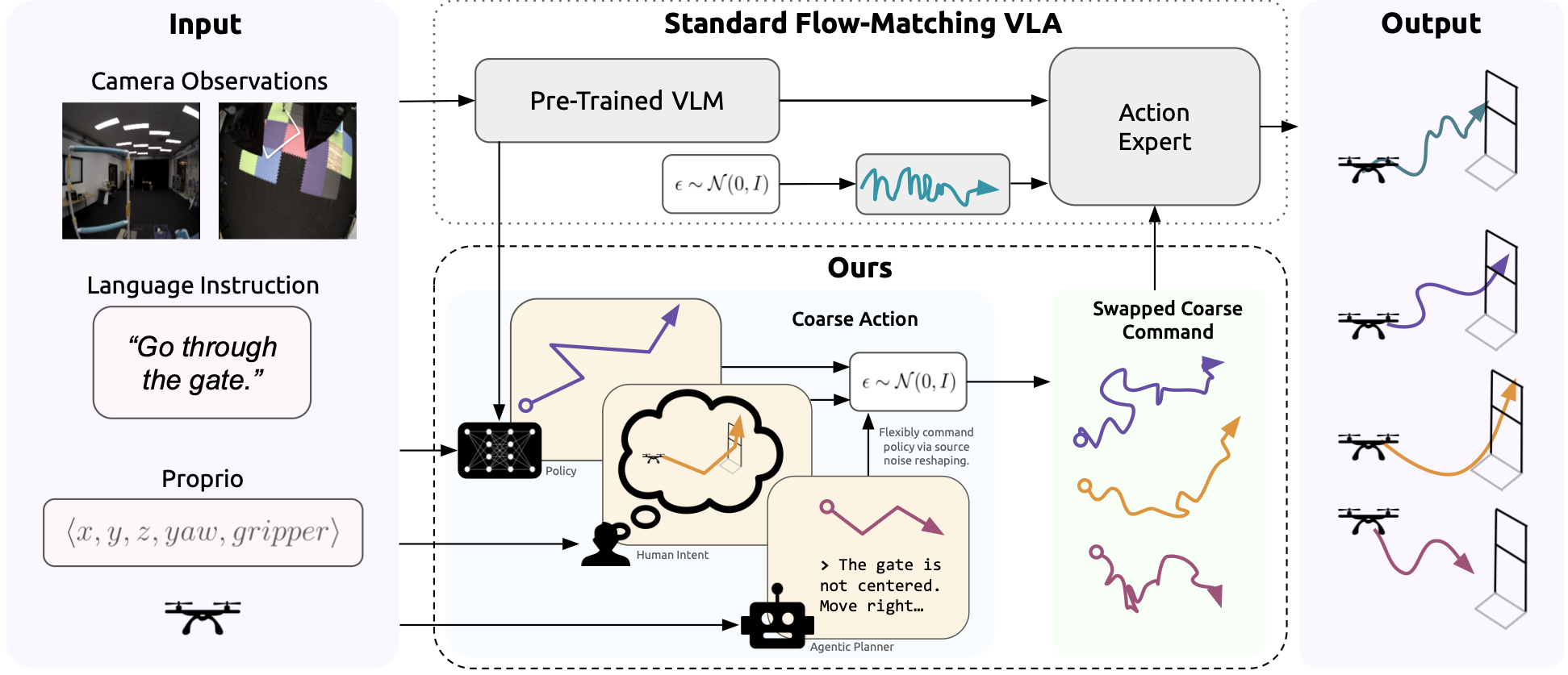}}

    \captionof{figure}{
        \textbf{Overview of our approach.}
        Our method modifies a pretrained flow-matching VLA through a coarse-to-fine manipulation of the sampled Gaussian noise, $\epsilon$, used by the flow matching action expert. We first predict coordinates in coarse motion space (blue), which represents net motion over time. We then replace the coarse component of $\epsilon$ with the predicted one (green), leaving the action expert to denoise the residual, fine-grained motion. Because the coarse motion space is physically meaningful, a learned head, a person, or an agent can propose coarse actions, enabling it to more effectively produce trajectories outside of its training distributions.
    }
    \label{fig:teaser}
}

\makeatother

\author{%
Denis Liu$^{1}$\thanks{Work done primarily during an internship at Toyota Research Institute.} \quad
Johnathan Tucker$^{2}$ \quad
Hang Liu$^{3,*}$ \quad
Shaoting Peng$^{1}$ \quad
Javier Yu$^{4}$ \\
\bfseries Yu Zeng$^{4}$ \quad
Rowan McAllister$^{4}$ \quad
Mac Schwager$^{2}$ \quad
Katherine Driggs-Campbell$^{1}$ \\
\normalfont $^{1}$University of Illinois Urbana-Champaign \quad
$^{2}$Stanford University \\
\normalfont $^{3}$University of California, Berkeley \quad
$^{4}$Toyota Research Institute
}

\iclrfinalcopy
\begin{document}
\maketitle
\begin{abstract}
\label{sec:abstract}
Robot policies are often trained on a relatively small corpus of demonstrations of a few tasks. In such low-data regimes, generative policies do not need to learn how their embodiments move because reproducing demonstrated trajectories is enough to fit the data. As a result, such policies tend to be competent only along those routes. To make best use of limited demonstrations, we separate where the robot goes from how it moves by writing the coarse motion of an action chunk into the source noise of a flow-matching policy. We fix an orthonormal basis whose coordinates, which we call the \textit{command}, represent displacement over time, and replace the component of the sampled Gaussian noise along this basis with the command. The command is constructed to be unchanged along the training path and absent from the regression target, leaving the flow to learn the residual, fine motion. A learned head predicts the command by default, an external planner or human operator can override it, and a scalar input sets how closely the policy follows it. On quadrotor gate navigation in simulation under visual shift, our policy improves success on the demonstrated tasks from 45\% to 73\% with $\pi_0$ and from 58\% to 92\% with $\pi_{0.5}$. Sketched commands steer the policy through out-of-distribution maneuvers such as orbits and figure-eights, in simulation and on hardware. Finally, we show a preliminary demonstration in which an agent pilots the policy by approving or overriding its proposed commands.

\end{abstract}

\section{Introduction}
\label{sec:introduction}
\begin{figure*}[t]
  \centering
  \includegraphics[width=\textwidth]{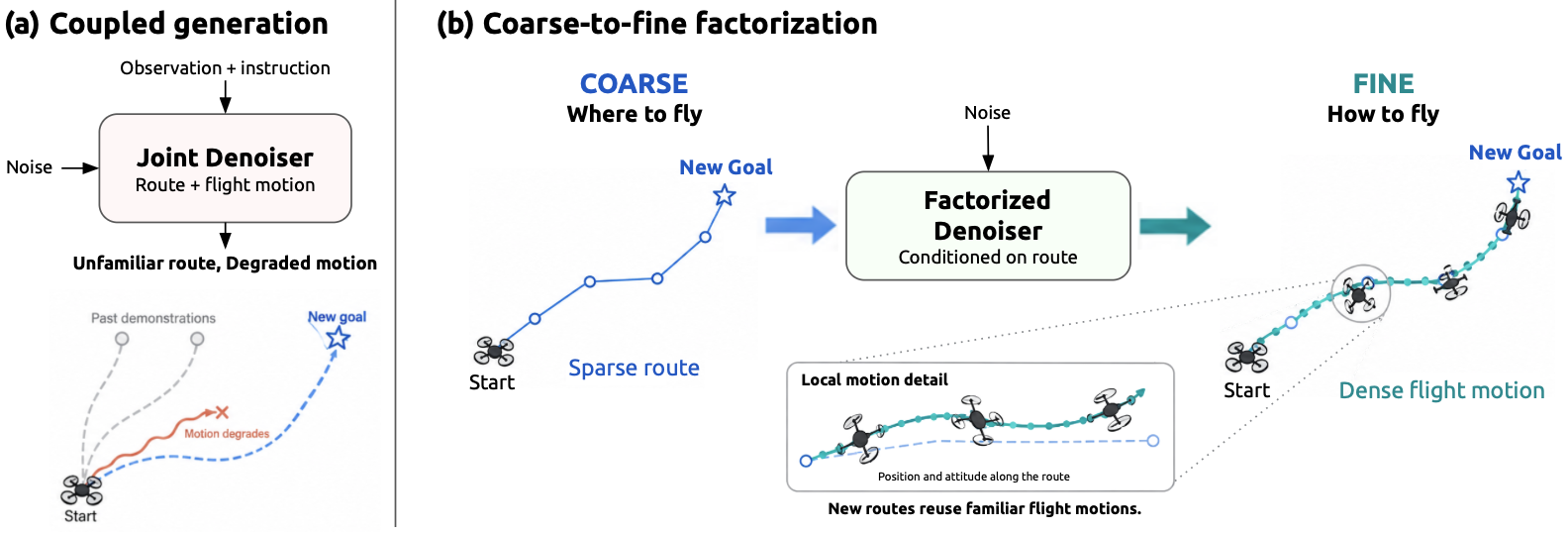}
  \caption{\textbf{Coupled generation vs.\ coarse-to-fine factorization.}
  \textbf{(a)}~A typical denoiser generates the route and the flight motion together
  from the observation and instruction. When given a new goal outside the
  demonstrated routes, both the route and the motion quality degrade.
  \textbf{(b)}~We factorize generation into two stages. The \emph{coarse} stage
  decides \emph{where to fly} by predicting a sparse route of waypoints to the
  new goal. The \emph{fine} stage decides \emph{how to fly}: a motion denoiser
  conditioned on that route generates dense flight motion (position and attitude).
  Because local motion is conditioned only on the route, familiar flight motion
  can be reused along new routes.}
  \label{fig:factorization}
\end{figure*}
Flow matching has become the standard generative backbone for vision-language-action (VLA) policies~\citep{ BlackK-RSS-25,nvidia2025gr00tn1openfoundation}. However, endowing VLAs with zero-shot capabilities remains relatively challenging~\citep{zhou2025exploring, kim2025finetuningvisionlanguageactionmodelsoptimizing, zhou2026liberoprorobustfairevaluation}. When data is limited to a small set of demonstrations across a few tasks (e.g., when simulation is unavailable or teleoperation is expensive), the typical approach is to perform supervised fine-tuning~\citep{DBLP:conf/rss/GhoshWPBMDHK0LT24, DBLP:conf/corl/KimPKXB0RFSVKBT24, liu2025what}. In such settings, the training objective provides little incentive for a generative policy to learn motion strategies that generalize across scenarios: with limited data, simply memorizing the training trajectories in a lookup-table-like manner may suffice to minimize the training loss, as discussed in~\citep{he2026demystifying, huang2026breakinglockin}. The result is a competent policy, but only along the demonstrated routes.

We argue that this behavior arises because the current training paradigm must derive both coarse trajectory (where to go) and finer movement (how the embodiment realizes the trajectory) simultaneously during denoising; this entanglement means that the action head cannot succeed at one without the other. For instance, when an unfamiliar destination requires a familiar movement, it is likely that the whole output will degrade, even if the destination is eventually supplied, making generalization impossible (Figure~\ref{fig:factorization}a). Therefore, we propose that separating these two capabilities by isolating only finer movement to the denoiser would allow it to understand \textit{how to move} even if the policy does not know where to move (Figure~\ref{fig:factorization}b). A natural question follows: how do we reliably train a model to learn these distinct capabilities?

Prior work demonstrates that the source distribution of a flow or diffusion model serves as a rich design surface. Learned source distributions accelerate and improve text-to-image generation~\citep{kim2026bettersourcebetterflow}, while refined initial noise can replace classifier-free guidance entirely~\citep{ahn2026a}. We propose utilizing this design surface to support coarse, low-dimensional intent of where to go, leaving the high-frequency residual detail to the denoising process. To do this, we fix a small set of directions in action-chunk space that capture coarse motion. Projecting an action chunk onto these directions yields a vector of coordinates that we call a \textit{command}, which acts as a summary of where the action chunk wants to go.
In tandem with the linearity of the stochastic interpolant~\citep{lipman2023flow, albergo2025stochasticinterpolantsunifyingframework}, the construction of the command has the property that the commanded movement is invariant along the training path and absent from the regression target, allowing the network to learn only the residual detail given the command rather than the command itself.

We study this factorization strategy on a quadrotor as aerial navigation tasks are well-suited to decomposition, with coarse motion corresponding to net displacement in space and fine motion involving smoothly navigating through obstacles and space. More specifically, we instantiate the command space as a 16-dimensional space, where each dimension specifies net translation or net yaw along a given axis over one of four temporal windows. Because these commands are physically meaningful, they can be authored by a learned predictor, an external planner, or a person. Furthermore, because factorization yields the ability to denoise atomic motions without explicitly training on them, commands can be treated as executable primitives, so the policy becomes steerable~\citep{wang2026insight, DBLP:journals/corr/abs-2602-13193} without a need to annotate or acquire any steering vocabulary. We evaluate this through an agent-in-the-loop interface in which an agent can interact with the policy by approving inferred commands or overriding them to perform out-of-distribution tasks.

In summary, our primary contributions are:
\begin{itemize}[leftmargin=*, itemsep=2pt, topsep=4pt]
    \item \textbf{Coarse and fine factorization of the action chunk.} We split each action chunk into a coarse command and fine motion, and write the command into the source of a flow-matching policy, so the flow learns the fine motion independently of the demonstrated routes.
    \item \textbf{Flexible command authoring.} Linearity of the command space allows the flow to be trained to carry the command unchanged, the command to decode to a readable coarse trajectory before denoising, and the command to be authored by a learned head, a planner, or a person at test time.
    \item \textbf{Real-world evaluation.} On a quadrotor, our policy matches a $\pi_0$ baseline on demonstrated tasks on hardware and outperforms it in simulation, flies sketched out-of-distribution routes, and, as a proof of concept, can be piloted by an agent to perform OOD tasks by approving or overriding policy-proposed commands.
\end{itemize}

\section{Related Work}
\label{sec:related_work}

\paragraph{Structured source distributions.} Flow and diffusion policies usually map an isotropic Gaussian to actions~\citep{lipman2023flow, Chi-RSS-23, BlackK-RSS-25}, yet the source can carry structure: data-dependent priors and couplings speed up training and straighten paths~\citep{lee2022priorgrad, tong2024improving}, learned or refined noise improves image generation~\citep{ahn2026a, kim2026bettersourcebetterflow}, and phase-preserving diffusion fixes the Fourier phase of the noise so that outputs stay structurally aligned with the input~\citep{zeng2026neuralremasterphasepreservingdiffusionstructurealigned}. In robot learning, noise has served as a latent action space for steering~\citep{wagenmaker2025steering, tang2026frs}, and sources have been initialized from action history or proprioception~\citep{a2a2026, kang2026warmpriorstraighteningflowmatchingpolicies, dai2026actiongenerationbeginlearnable}, indexed by latent motion primitives~\citep{Machado2026FlowingWP}, or selected for prefix consistency~\citep{ho2026startrightarriveright}. These sources are chosen for efficiency or optimized for steering, and the policy still learns the entire action; fine-tuned on few demonstrations, such policies tend to repeat trained behaviours regardless of instruction~\citep{fang2026visionoverrideslanguageevaluating, huang2026breakinglockin}. Following phase-preserving diffusion, we instead write the coarse component of the chunk into a low-dimensional subspace of the source and train the flow to carry it and supply the rest of the motion. The remaining source dimensions stay Gaussian, so methods such as noise-space reinforcement learning~\citep{wagenmaker2025steering} and learned source priors~\citep{kang2026warmpriorstraighteningflowmatchingpolicies,dai2026actiongenerationbeginlearnable} can be combined with ours.%

\paragraph{Trajectory conditioning and guided sampling.} Policies have been conditioned on trajectory sketches~\citep{gu2023rttrajectory, pmlr-v270-sundaresan25a}, point tracks~\citep{DBLP:conf/rss/WenLS0D0A24}, VLM-predicted paths~\citep{li2025hamster}, editable visual traces~\citep{DBLP:journals/corr/abs-2508-07917}, and in-context demonstrations~\citep{vosylius2024instant, patel2026bpp}, but conditioning is an input the policy may learn to ignore. Other methods leave the policy unchanged and constrain its samples at inference, by denoising from a corrupted guide~\citep{meng2022sdedit}, overwriting or projecting intermediate samples~\citep{janner2022diffuser, wang2023zeroshot, christopher2024constrained}, or steering toward sketches and learned dynamics~\citep{wang2025policysteering, du2025dynaguidesteeringdiffusionpolices}. In contrast, our command is neither an auxiliary conditioning signal nor an inference-time constraint. Rather, because it is embedded directly in the action representation and carried by the flow, a learned head, planner, or human could write to the same command space to be decoded into a coarse trajectory before execution.

\section{Background}
\label{sec:background}
\label{sec:background}

\label{subsec:flow_matching}

We consider policies that map an observation $o$, comprising camera images, proprioceptive state, and language instructions, to a trajectory chunk of $H$ future $d$-dimensional actions, flattened to $a \in \mathbb{R}^{Hd}$~\citep{Chi-RSS-23, BlackK-RSS-25}. Flow matching~\citep{lipman2023flow} trains a continuous-time vector field $v_\theta$ to transport a source distribution $p_1(z)$ to the target action distribution $p_0(a)$. Given a source noise sample $z \sim \mathcal{N}(0, I_{Hd})$ and a ground-truth action chunk $a \sim p_0(a)$, we define the linear stochastic interpolant $x_t$ over time $t \in [0,1]$ as
\begin{equation}
    x_t = t z + (1 - t) a, \qquad t \in [0, 1],
    \label{eq:linear_interpolant}
\end{equation}
which is linear in both endpoints $z$ and $a$. The velocity along this path is $\frac{\mathrm{d}x_t}{\mathrm{d}t} = z - a$. The flow matching training objective regresses the parameterized velocity field $v_\theta$ conditioned on observation $o$ directly onto this vector:
\begin{equation}
    \mathcal{L}(\theta) = \mathbb{E}_{t \sim U[0,1],\, a \sim p_0,\, z \sim \mathcal{N}(0, I)}\left[ \left\| v_\theta(x_t, t, o) - (z - a) \right\|^2 \right].
    \label{eq:flow_matching_loss}
\end{equation}
At inference, the policy draws an initial source sample $z \sim \mathcal{N}(0, I_{Hd})$ at $t=1$ and integrates $v_\theta(x_t, t, o)$ backwards from $t=1$ to $t=0$ using deterministic Euler numerical integration:
\begin{equation}
    x_{t - \Delta t} = x_t - \Delta t \cdot v_\theta(x_t, t, o),
    \label{eq:euler_step}
\end{equation}
yielding an executed action chunk $\hat{a} = x_0$. The robot executes a prefix of $\hat{a}$ and replans asynchronously. We instantiate $v_\theta$ building upon $\pi_0$~\citep{BlackK-RSS-25}, which uses a vision-language backbone alongside an action expert, fine-tuned on our domain.

\pgfplotsset{compat=1.18}
\usetikzlibrary{positioning}
\providecommand{\diag}{\operatorname{diag}}

\section{Method}

\subsection{Commands in the Source Distribution}
\label{subsec:commands_source}

Let $U \in \mathbb{R}^{Hd \times K}$ be a matrix with orthonormal columns ($U^\top U = I_K$), defining a $K$-dimensional linear subspace of the $Hd$-dimensional action chunk space. We define the coarse command $c \in \mathbb{R}^K$ of an action chunk $a \in \mathbb{R}^{Hd}$ as the coordinates of its projection onto this subspace:
\begin{equation}
    c = U^\top a.
    \label{eq:command_def}
\end{equation}
Applying $U^\top$ to the linear stochastic interpolant $x_t = t z + (1-t) a$ from Section~\ref{subsec:flow_matching} yields
\begin{equation}
    U^\top x_t  = t U^\top z + (1-t) U^\top a.
    \label{eq:carry_identity}
\end{equation}
During training, we construct the source noise sample $z$ such that the coordinates of its projection onto the span of $U$ precisely equals the command $c$ of the target data chunk $a$. Drawing standard Gaussian noise $\epsilon \sim \mathcal{N}(0, I_{Hd})$, we set:
\begin{equation}
    z = (I_{Hd} - UU^\top)\epsilon + U c.
    \label{eq:source_construction}
\end{equation}
Equation~\ref{eq:source_construction} replaces the components of $\epsilon$ within the command subspace with $c$, while leaving the orthogonal complement $(I_{Hd} - U U^\top) \epsilon$ as standard Gaussian noise. Substituting Equation~\ref{eq:command_def} and ~\ref{eq:source_construction} into Equation~\ref{eq:carry_identity} gives $U^\top x_t = t c + (1-t) c = c$ for all $t \in [0, 1]$. Consequently, the command is strictly invariant along the entire interpolant path in training.

Furthermore, the flow matching regression target $z - a$ satisfies:
\begin{equation}
    U^\top (z - a) = U^\top z - U^\top a = c - c = 0.
    \label{eq:zero_target}
\end{equation}
Because the regression target has exactly zero component along the command subspace, the vector field is explicitly trained to maintain $U^\top v_\theta(x_t, t, o) = 0$,  making carrying the command a property of the training objective rather than, for instance, an auxiliary loss term or classifier-free guidance heuristic.

At inference, we sample $\epsilon \sim \mathcal{N}(0, I_{Hd})$, substitute a desired command vector $c \in \mathbb{R}^K$ into Equation~\ref{eq:source_construction}, and integrate $v_\theta(x_t, t, o)$ using deterministic Euler steps (Equation~\ref{eq:euler_step}). We show empirically in Section~\ref{subsec:ood} that the flow reuses its learned fine motion when provided previously unseen commands.%

\subsection{Choice of Command Space}
\label{subsec:command_space}

We instantiate $U$ using prefix-sum displacement functionals over four control channels (forward, lateral, vertical translation, and yaw rate) across four temporal horizons\footnote{Specifically, horizon steps $H_1=6, H_2=12, H_3=25, H_4=50$ out of $H=50$ steps.}. Gram-Schmidt orthonormalization is applied to the resulting $K$=16 linear functionals to yield the orthonormal columns of $U \in \mathbb{R}^{Hd \times K}$. Each coordinate of $c = U^\top a$ thus represents the net integrated motion along a specific spatial axis over a defined time window.
High-frequency motion details—such as trajectory curvature, velocity profiling, and local obstacle avoidance—occupy the $(Hd - K)$-dimensional orthogonal complement $(I_{Hd} - U U^\top)$ and are dynamically inferred by $v_\theta$ from the visual observation $o$. We discuss alternative choices of command space in Appendix~\ref{app:basis}.

\begin{figure*}[t]
\centering
\begin{minipage}[t]{0.19\textwidth}\centering
  \includegraphics[width=\linewidth]{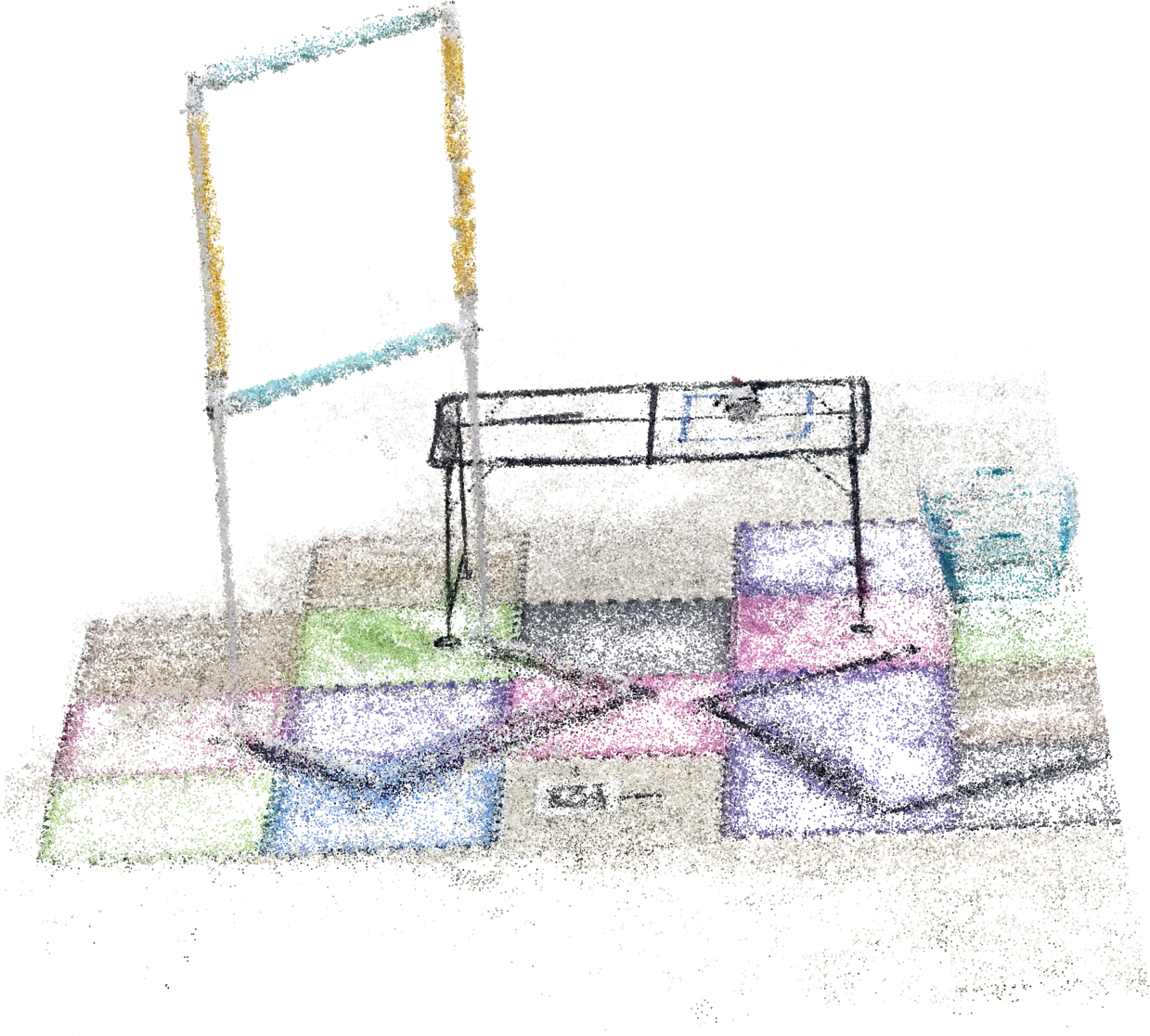}\\[2pt]
  {\small (a) Left Gate}
\end{minipage}\hfill
\begin{minipage}[t]{0.19\textwidth}\centering
  \includegraphics[width=\linewidth]{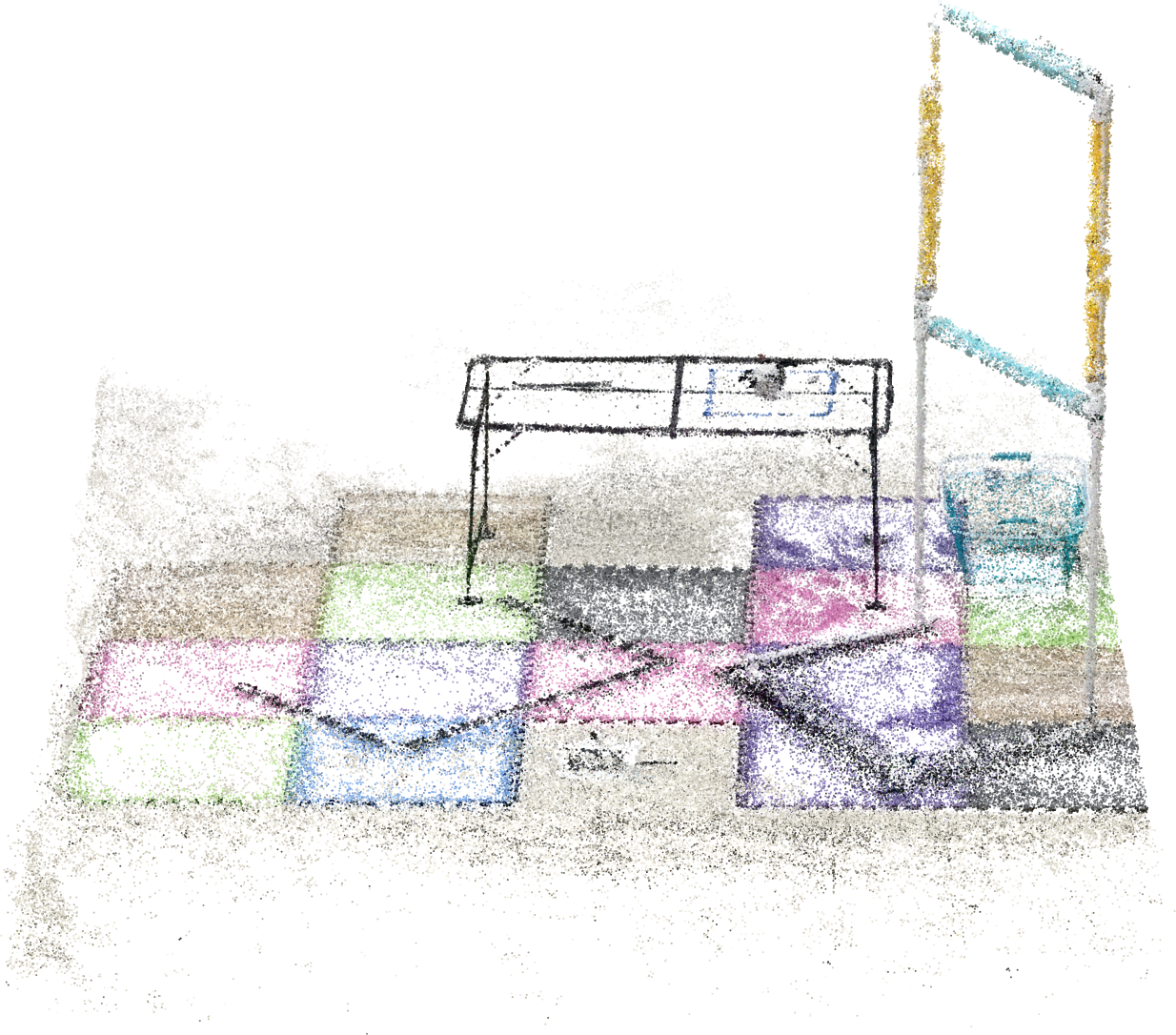}\\[2pt]
  {\small (b) Right Gate}
\end{minipage}\hfill
\begin{minipage}[t]{0.19\textwidth}\centering
  \includegraphics[width=\linewidth]{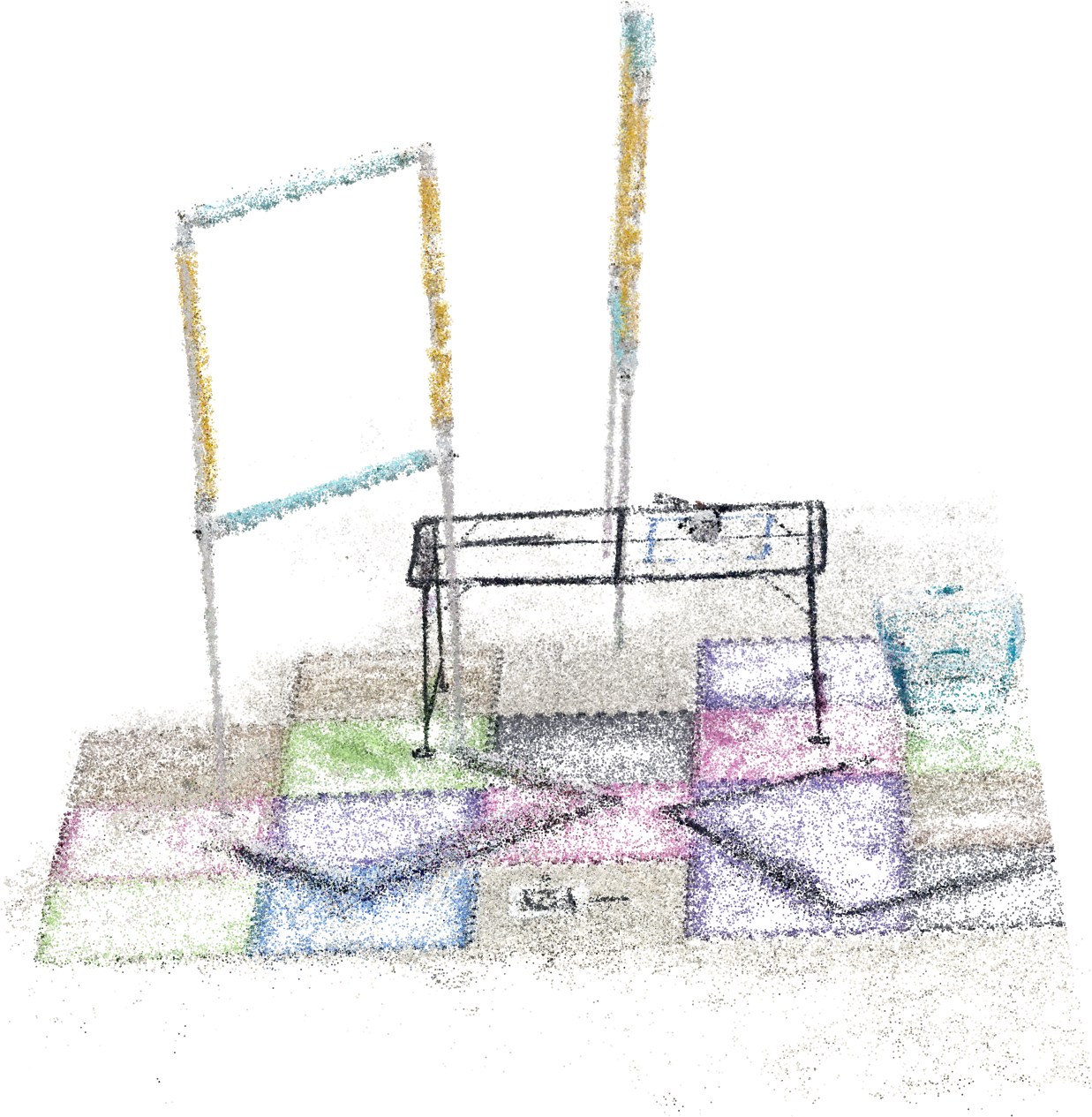}\\[2pt]
  {\small (c) Figure-Eight}
\end{minipage}\hfill
\begin{minipage}[t]{0.19\textwidth}\centering
  \includegraphics[width=\linewidth]{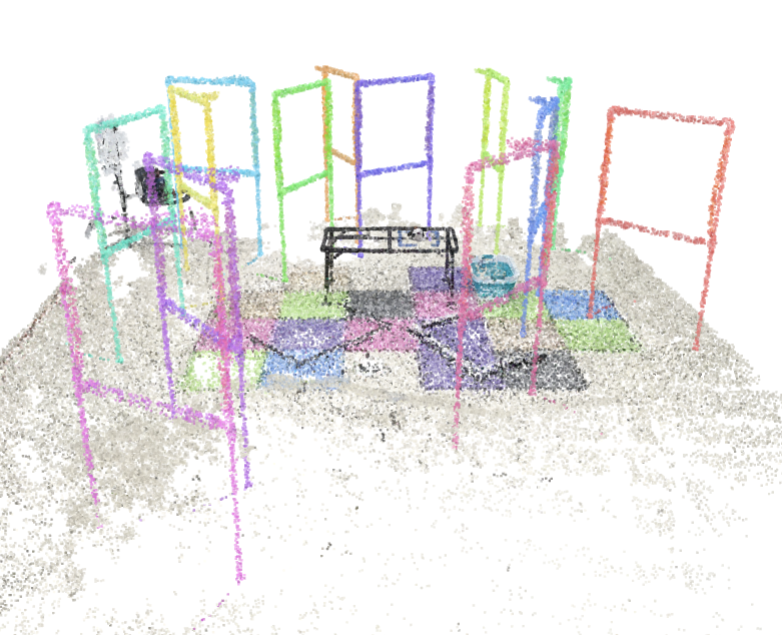}\\[2pt]
  {\small (d) Arbitrary Gates}
\end{minipage}
\caption{\textbf{Evaluation scenes as point clouds.} (a, b)~The two
demonstrated tasks. (c)~The figure-eight scene, which adds a center gate
that no demonstration visits. (d)~The 13 arbitrary gate poses.}
\label{fig:scenes}
\end{figure*}

\subsection{Uncertainty Conditioning}
\label{subsec:uncertainty_conditioning}

To allow flexible adherence when commands are noisy or conflicting, we train the policy to accept an explicit uncertainty estimate $\sigma$. During training, the command component of the source sample $z$ is corrupted by additive noise:
\begin{equation}
    z_\sigma = \epsilon - U U^\top \epsilon + U (c + \sigma \cdot \zeta), \qquad \zeta \sim \mathcal{N}(0, I_K),
    \label{eq:noisy_source}
\end{equation}
where $\zeta$ is scaled per-coordinate by the empirical standard deviation of that command coordinate, and the scalar uncertainty level $\sigma \in [0, \sigma_{\max}]$ is drawn uniformly at random. The scalar $\sigma$ is provided directly as an additional input to $v_\theta(x_t, t, o, \sigma)$. Crucially, the regression target $z_\sigma - a$ retains its uncorrupted clean action target $a$, training $v_\theta$ to treat $c$ as an observation of the underlying motion with a known noise level $\sigma$.

At inference time, setting $\sigma=0$ recovers the noiseless case of Section~\ref{subsec:commands_source}, while setting $\sigma > 0$ provides calibrated slack, allowing the input conditioning to override the command when it contradicts the specified coarse path. When using a learned predictor to author commands, $\sigma$ is dynamically mapped from the predictor's predictive variance using a monotonic calibration function fitted on held-out demonstration data.

\subsection{Test Time Command Authoring}
\label{subsec:authoring_commands}

Because the command space consists of $K$ physically meaningful kinematic scalars, commands can be generated by arbitrary upstream authors at test time:
\begin{enumerate}
    \item \textbf{Learned Predictor.} Our policies use a Mixture Density Network (MDN) head trained jointly on top of the vision-language backbone representations. At inference, commands are selected from the dominant mixture component.
    \item \textbf{Interactive Route Sketching.} Human operators can author commands directly via a 2D sketch interface. A polyline sketched on a camera view is resampled by arc length at the robot's nominal speed, converted to a synthetic action track, and projected into command space via $c_{\text{sketch}} = U^\top a_{\text{synth}}$ over a sliding window anchored at the vehicle's nearest path point. Closed-loop lateral tracking is maintained using a decay-curve rejoin construction.
     \item \textbf{Agent in the Loop.} At each replan, an agent sees the camera images and the Learned Predictor's command decoded as a coarse trajectory $Uc$, and either approves it or replaces it with a relative displacement, which is projected into command space in the same way as a sketch.
\end{enumerate}

\section{Experiments}
\label{sec:experiments}

We design the experiments to answer four questions.
(1)~Does splitting the chunk into a command and a residual cost anything
on the demonstrated tasks, and does it help under visual shift
(Section~\ref{subsec:task_success})?
(2)~How well does uncertainty work
(Section~\ref{subsec:trust})?
(3)~Can a person steer the policy along routes that demonstrations do not  cover (Section~\ref{subsec:ood})?
(4)~Can an agent pilot the policy through the command channel
(Section~\ref{subsec:agentic_exps})?

\subsection{Experimental Setup}
\label{subsec:exp_setup}

\textbf{Platform and simulation.} The policy controls a quadrotor from
onboard camera images. An action chunk is $H = 50$ steps of per-step displacements
$(\Delta x, \Delta y, \Delta z)$ and yaw increments $\Delta\psi$ in the
motion-capture frame~\citep{tucker2026pimakeflyphysicsguided}. Simulation
renders a 3D Gaussian Splatting (GS)
reconstruction~\citep{DBLP:journals/tog/KerblKLD23} of the flight room in
the four layouts of Figure~\ref{fig:scenes}. The two single-gate layouts
match the room in which the demonstrations were collected, and the other
two are built with GS editing~\citep{shorinwa2024splat}.

\textbf{Policies.} The training set contains 100 real demonstrations,
50 through the left gate and 50 through the right gate, flown by a human
pilot. We fine-tune two policies from the same $\pi_0$ checkpoint for
5{,}000 steps: a standard fine-tune, labeled $\pi_0$, and a fine-tune with
the command channel, labeled \emph{ours}. Unless stated otherwise, ours
sets $\sigma$ from the head's predictive variance
(Section~\ref{subsec:uncertainty_conditioning}). All
sketch and agent experiments use our checkpoint.
In Section~\ref{subsec:task_success}, we also train a pair of policies
from a $\pi_{0.5}$
checkpoint~\citep{intelligence2025pi05visionlanguageactionmodelopenworld}
to evaluate whether our method also improves a stronger base policy.
Further training details are in Appendix~\ref{app:pi05}.

\textbf{Baselines.} On the demonstrated tasks we compare against the
$\pi_0$ fine-tune. For sketched routes, we compare against three ways of
imposing the same command $c_{\text{sketch}}$ on the $\pi_0$ fine-tune.
\emph{Injected sketch} writes $c_{\text{sketch}}$ into the source noise
with Equation~\ref{eq:source_construction} and changes nothing else.
\emph{SDEdit}~\citep{meng2022sdedit} partially noises the sketch's action
track to $x_{t_0} = t_0\,\epsilon + (1-t_0)\,a_{\text{sketch}}$ with
$t_0 = 0.5$ and denoises from there. \emph{Velocity projection} injects
the command in the same way and also removes the command component of the
predicted velocity at every integration step,
$v_\theta \leftarrow (I_{Hd} - UU^\top)\,v_\theta$, so that
$U^\top x_t = c_{\text{sketch}}$ holds exactly throughout denoising. In the
agent experiments, the baseline executes the agent's primitives directly
as waypoints, without the policy.

\textbf{Metrics.} We model the drone as a sphere with radius 18 cm. A flight
succeeds when the sphere crosses the plane of each gate inside its
opening, in the correct direction and order, without touching a post. A
failure either misses the opening or touches a post. A sketched route is
completed when it is flown to its end, and its tracking error is the mean
distance between the flown path and the sketch, taken as a median over
flights.

\textbf{Protocol.} In simulation we run 100 flights per demonstrated gate,
5 flights at each of the 13 arbitrary gate poses, and 50 flights each for
the orbit and the figure-eight. On hardware we run 10 flights per
demonstrated gate and 5 flights each for the orbit and the figure-eight.
Methods compared on the same sketched route use the same sketch and seeds.

\subsection{Task Success on Demonstrated Tasks}
\label{subsec:task_success}

\begin{figure}[t]
\centering
\begin{minipage}[t]{0.42\linewidth}\centering
  \includegraphics[width=\linewidth]{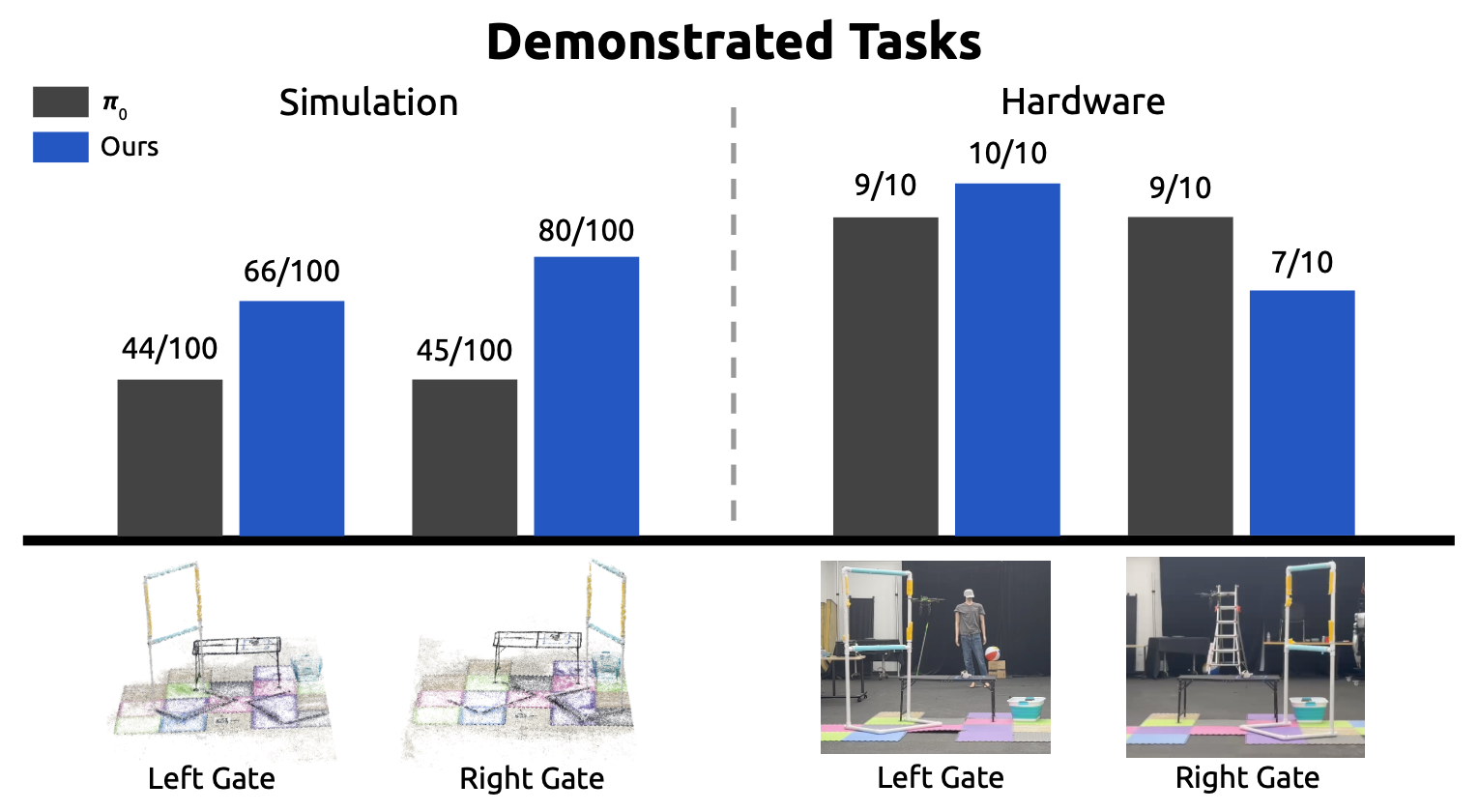}
  \caption{\textbf{Demonstrated tasks.} Success of $\pi_0$ and ours,
  both trained on the same 100 real demonstrations. Simulated images
  differ from the training images, so simulation also measures robustness
  to visual shift.}
  \label{fig:results}
\end{minipage}\hfill
\begin{minipage}[t]{0.55\linewidth}\centering
  \includegraphics[width=\linewidth]{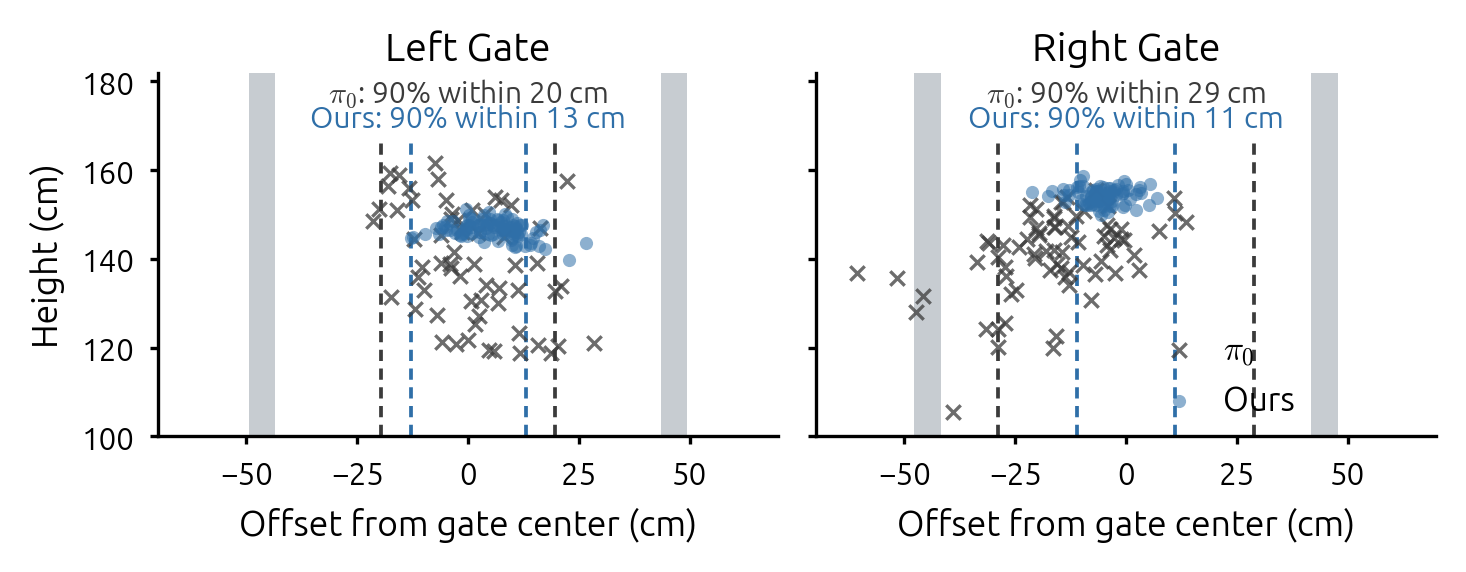}
  \caption{\textbf{Gate crossings in simulation.} Each marker is one
  crossing of the gate plane. Dashed lines enclose 90\% of each policy's
  crossings, and gray bars mark the gate posts.}
  \label{fig:crossings}
\end{minipage}
\end{figure}

We first ask whether splitting the chunk into a command and a residual
hurts the tasks the policy was trained on by evaluating in two settings.
On hardware, the observations match the training distribution. In
simulation, the Gaussian-splat renderings introduce a visual shift. The
splat is reconstructed from a handheld phone capture rather than from the
drone's own cameras, so the rendered views differ from the training
images in color, sharpness, and exposure, and contain reconstruction
artifacts such as floaters and blurred texture where the capture was
sparse (Figure~\ref{fig:real_vs_splat}).

\begin{wraptable}[10]{r}{0.44\linewidth}
\vspace{-4pt}
\centering\small\setlength{\tabcolsep}{4pt}
\caption{\textbf{Two backbones.} Simulated success on the
demonstrated tasks, 100 flights per gate.}
\label{tab:backbones}
\begin{tabular}{ll ccc}
\toprule
Backbone & Policy & Left & Right & Total \\
\midrule
\multirow{2}{*}{$\pi_0$}     & Fine-tune & 44 & 45 & 89/200 \\
                             & Ours      & \textbf{66} & \textbf{80} & \textbf{146/200} \\
\midrule
\multirow{2}{*}{$\pi_{0.5}$} & Fine-tune & 25 & 90 & 115/200 \\
                             & Ours      & \textbf{88} & \textbf{96} & \textbf{184/200} \\
\bottomrule
\end{tabular}
\vspace{-8pt}
\end{wraptable}

On hardware, both policies are near ceiling, with 18/20 flights for
$\pi_0$ and 17/20 for ours, a difference within the variance of 10 trials
per gate (Figure~\ref{fig:results}). In simulation the gap opens, where ours
succeeds in 146/200 flights and $\pi_0$ in 89/200. Most of the gain comes
from fewer missed openings, 19 for ours against 69 for $\pi_0$. Our
crossings are also closer to the center of the opening
(Figure~\ref{fig:crossings}): 90\% of them fall within 13\,cm of the
center at the left gate and 11\,cm at the right gate, against 20\,cm and
29\,cm for $\pi_0$.

With $\pi_{0.5}$, the fine-tune succeeds in 115/200 flights and ours in
184/200 (Table~\ref{tab:backbones}), demonstrating that the gain holds
for a stronger base model and does not rely on the $\pi_0$ fine-tune
being a weak baseline.

We attribute the gain to two properties of the command channel. First,
the head predicts a 16-dimensional command instead of a full action
chunk. A low-dimensional summary of coarse motion is easier to predict
from shifted observations, and since errors in coarse motion are what
carry the drone into states the demonstrations never visited, fewer of
them limit compounding covariate shift. This agrees with the drop in
missed openings. Second, the trust input $\sigma$ lets the flow correct
commands the head is unsure of instead of following them into a failure,
which we examine next.

\subsection{Effect of the Trust Input $\sigma$}
\label{subsec:trust}

\begin{wrapfigure}{r}{0.48\linewidth}
    \vspace{-12pt}
    \centering
    \includegraphics[width=\linewidth]{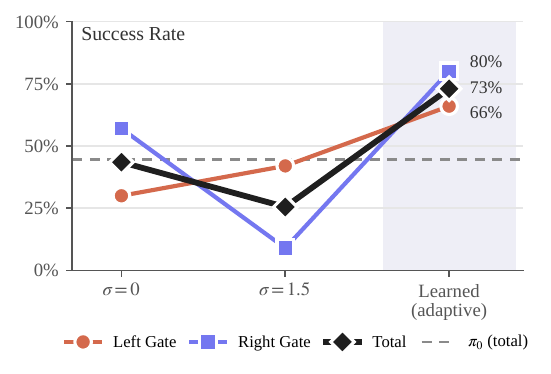}
    \vspace{-16pt}
    \caption{\textbf{Trust input.} Simulated success on the demonstrated
    tasks with $\sigma$ fixed or set by the head. Dashed line: total
    success of $\pi_0$.}
    \label{fig:trust}
    \vspace{-10pt}
\end{wrapfigure}

We ablate the uncertainty input $\sigma$ to measure its effect on task success. To isolate the role of $\sigma$, we rerun the demonstrated tasks in
simulation with $\sigma$ fixed instead of set by the head, using the same
100 flights per gate and the same seeds as Figure~\ref{fig:results}.
Both fixed settings fail, in opposite ways (Figure~\ref{fig:trust}).

With $\sigma = 0$, the policy treats every command as reliable and tracks
it as closely as it can. When the head's command is wrong under visual
shift, the policy follows it and touches the left gate's posts in 69 of
100 flights. Total success drops to 87/200, no better than $\pi_0$, so
predicting the command is not enough on its own. With $\sigma$ at its cap
of $1.5$, the command barely steers the flight and the policy misses the
gates in most flights, reaching only 51/200. The flow was trained to rely
on the command for the route and does not recover the route from the
image alone.

Setting $\sigma$ from the head's predictive uncertainty lies between
these extremes: the policy follows confident commands and relies on the
image where the head is uncertain. The gain in
Section~\ref{subsec:task_success} therefore needs both parts, predicting
the coarse motion and letting the flow correct it when the prediction is
unreliable.
Additionally, we evaluated the policy at six fixed values of $\sigma$ (Table~\ref{tab:sigma_sweep}, Appendix~\ref{app:sigma_sweep}) to test whether a fixed $\sigma$ could reach the performance of an adaptive one. The best fixed value, $\sigma = 0.25$, has 128/200 success, underperforming the learned $\sigma$'s 146/200.

\subsection{Out-of-Distribution Route Following}
\label{subsec:ood}
\begin{figure}[t]
\centering
\includegraphics[width=0.8\linewidth]{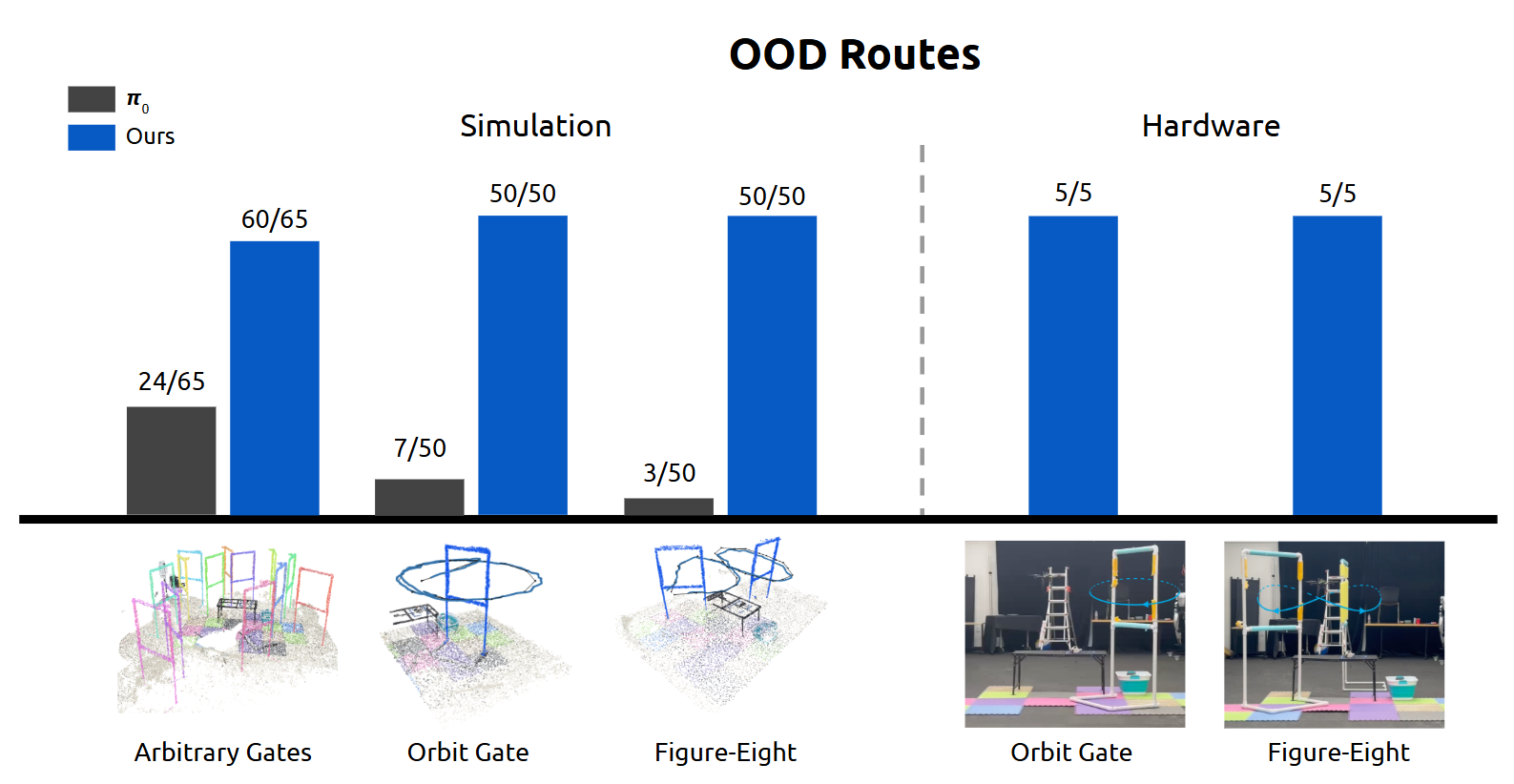}
\caption{\textbf{OOD routes.} Success on sketched routes that no
demonstration covers. For $\pi_0$, the sketched command is written into
its source noise (Equation~\ref{eq:source_construction}). Arbitrary Gates
flies 5 trials at each of the 13 gate poses in Figure~\ref{fig:scenes},
and Orbit Gate flies in the Right Gate scene. Hardware flights were run
for ours only.}
\label{fig:ood}
\end{figure}

\begin{table}[t]\centering\small\setlength{\tabcolsep}{4pt}
\caption{\textbf{Ways of imposing a sketched command, in simulation.} Completed routes and tracking error (median over flights). All baselines impose the command on the $\pi_0$ fine-tune of Figure~\ref{fig:results}. Left: flown paths per method; red flights did not complete the route, dots mark gate contact, and crosses mark flights that ran out of time.}
\label{tab:steering}
\begin{minipage}[c]{0.49\linewidth}
  \includegraphics[width=\linewidth]{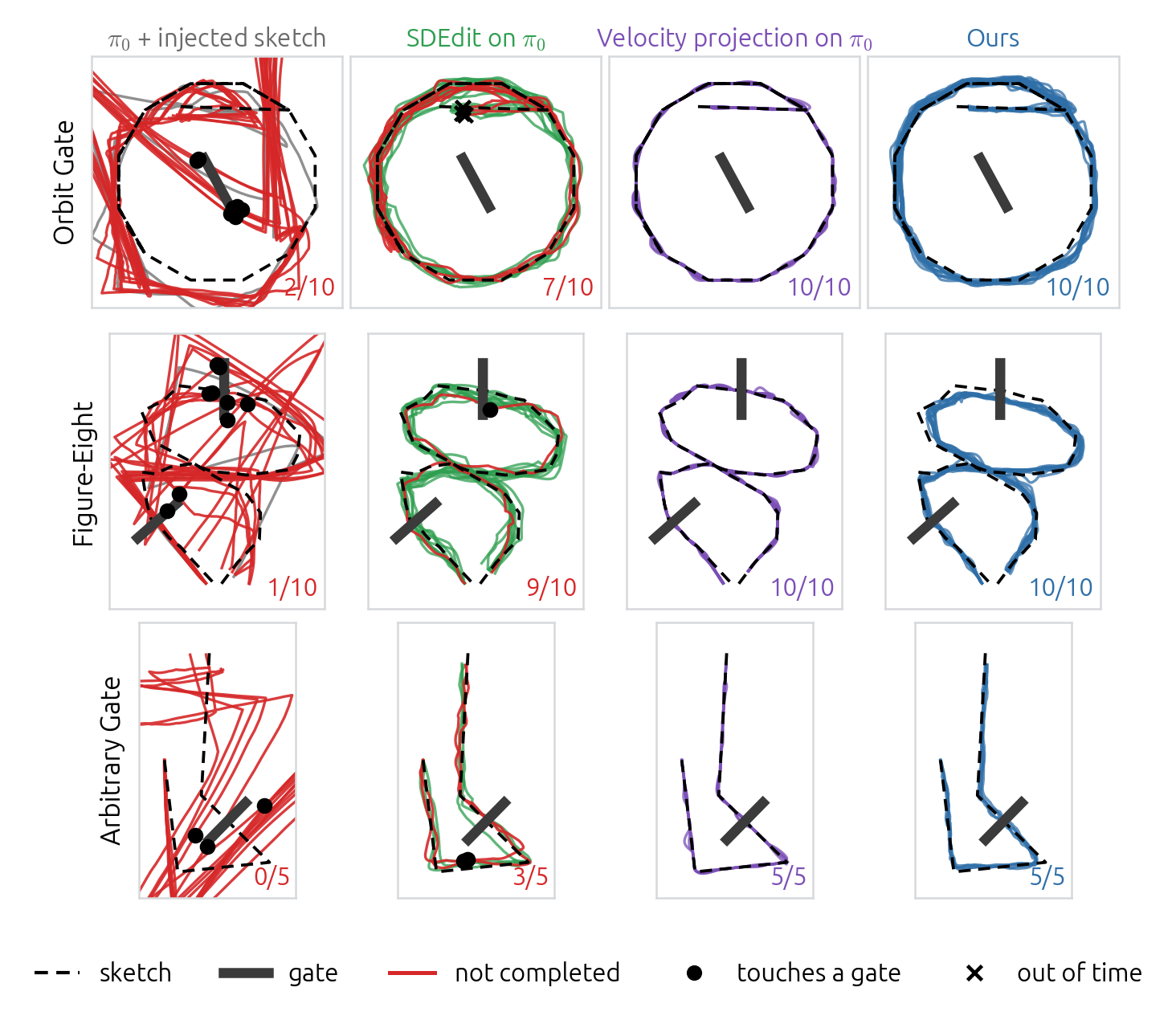}
\end{minipage}\hfill
\begin{minipage}[c]{0.5\linewidth}\centering
\begin{tabular}{l ccc}
\toprule
 & \begin{tabular}[b]{@{}c@{}}Arbitrary\\Gates\end{tabular}
 & \begin{tabular}[b]{@{}c@{}}Orbit\\Gate\end{tabular}
 & \begin{tabular}[b]{@{}c@{}}Figure-\\Eight\end{tabular} \\
\midrule
\multicolumn{4}{l}{\textit{Completed}} \\
\midrule
$\pi_0$ + sketch     & 24/65 & 7/50 & 3/50 \\
SDEdit     & 58/65 & 37/50 & 47/50 \\
Vel. Proj.            & \textbf{65/65} & \textbf{50/50} & \textbf{50/50} \\
Ours         & 60/65 & \textbf{50/50} & \textbf{50/50} \\
\midrule
\multicolumn{4}{l}{\textit{Tracking error (cm)}} \\
\midrule
$\pi_0$ + sketch     & 26.8 & 74.4 & 43.8 \\
SDEdit     & 5.4 & 5.7 & 6.1 \\
Vel. Proj.           & \textbf{0.9} & \textbf{1.0} & \textbf{1.4} \\
Ours         & 4.9 & 4.5 & 6.2 \\
\bottomrule
\end{tabular}
\end{minipage}
\end{table}

We next ask whether the policy can fly routes that no demonstration
covers. A person draws each route with the sketch interface
(Section~\ref{subsec:authoring_commands}), and the resulting command
$c_{\text{sketch}}$ is given to the policy without further tuning.

Injecting the command into the source of $\pi_0$ is not enough. It
completes 24/65, 7/50, and 3/50 routes (Figure~\ref{fig:ood}) and drifts
tens of centimeters from the sketch (Table~\ref{tab:steering}), because a
flow that was never trained to carry a command in its source largely
ignores it. Ours was trained to carry the command and supply only the
residual motion. It completes 60/65 arbitrary-gate flights, where all
five failures are slight grazes of a post, and every orbit and
figure-eight flight. To demonstrate feasibility on hardware, we also flew the orbit and the figure-eight on the real drone five times each, for which it had a 100\% success rate~(Figure~\ref{fig:ood}).

Methods that enforce the command more strongly at inference also
succeed. Velocity projection completes every route with under 2\,cm of
tracking error, and SDEdit completes most of them
(Table~\ref{tab:steering}). All four methods use the same command space
and differ only in how they impose the command during denoising, so the
command space by itself is enough to steer the flow along a good sketch.
Ours tracks the sketch less tightly because $\sigma$ leaves it room to
deviate from the command, which is relevant in two cases. Without an
author, ours predicts its own command (Section~\ref{subsec:task_success}).
Given a flawed sketch that passes 7\,cm from a gate post, a version of
ours trained with more data moves away from the sketch and clears the
post, while velocity projection and SDEdit follow the sketch into it
(Appendix~\ref{app:more_data}).

\subsection{Agent as Command Author}
\label{subsec:agentic_exps}

\begin{table}[t]\centering\small\setlength{\tabcolsep}{7pt}\renewcommand{\arraystretch}{1.25}
\caption{\textbf{Agent as command author.} Success in simulation over 5
trials per task. The agent pilots the drone either through our command
channel, approving or overriding the policy's proposed command, or by
issuing waypoints directly to the controller.}
\label{tab:agent}
\begin{tabular}{l ccc}
\toprule
 & \multicolumn{2}{c}{\claudelogo\;Claude Sonnet 5} & \claudelogo\;Claude Opus 5 \\
\cmidrule(lr){2-3}\cmidrule(lr){4-4}
Task & \wpicon\;Waypoints & \cmdicon\;Ours & \cmdicon\;Ours \\
\midrule
Find the mannequin (start facing away) & \res{0}{wpc} & \res{3}{oursc} & \res{4}{oursc} \\
One circle around the center gate      & \res{4}{wpc} & \res{2}{oursc} & \res{3}{oursc} \\
Left gate, then find the mannequin     & \res{1}{wpc} & \res{2}{oursc} & \res{4}{oursc} \\
\midrule
Total & 5/15 & 7/15 & \textbf{11/15} \\
\bottomrule
\end{tabular}
\end{table}

Finally, we ask whether an agent with no experience of the platform can
pilot the policy through the command channel. The agent receives a
written task description, a small set of movement primitives, and a
budget of moves. At each replan, it sees the camera images and the
policy's own proposal decoded as a coarse trajectory $U\hat{c}$, where
$\hat{c}$ is the command predicted by the head. It either approves the
proposal or emits a primitive, which is converted to a command in the
same way as a sketch (Section~\ref{subsec:authoring_commands}). Both
prompts are given in Appendix~\ref{app:prompt}. We evaluate Claude
Sonnet~5 and Claude Opus~5 in simulation on three tasks that no
demonstration covers.

Through the command channel, both agents complete every task at least
twice (Table~\ref{tab:agent}). With the same agent, the command channel
succeeds in 7/15 trials and waypoints in 5/15, and Opus raises success to
11/15. The command channel helps most on the tasks that require finding
the mannequin (3/5 vs.\ 0/5, and 2/5 vs.\ 1/5). There the agent only has
to decide where to go and can leave the approach to the policy's trained
behavior. Waypoints do better on circling the center gate (4/5 vs.\ 2/5),
a purely geometric route where specifying each move directly is enough.
On hardware, Sonnet completes \emph{left gate, then find the mannequin}
in both of two trials.

Most failures come from the agent's own decisions rather than from how
the policy executes its commands, for example misjudging which side of
the frame the mannequin is on or how far away it is (Figure~\ref{fig:agent_qual}). This agrees with the
gain from Sonnet to Opus: success rises with the agent's capability while
the command channel stays the same.

\section{Discussion and Conclusion}
\label{sec:discussion}

We proposed writing the coarse component of an action chunk into the
source noise of a flow-matching policy, so that carrying the command
becomes a property of the training objective and the flow learns only
the fine motion. Trained on 100 real demonstrations of two gates, the
policy raises simulated success under visual shift from 89/200 to
146/200 over a $\pi_0$ fine-tune, and flies unseen orbits,
figure-eights, and gates from a sketched command in simulation and on
hardware. These results show that with few demonstrations, separating
where to go from how to fly lets the policy reuse the motion it learned
on new routes, and that predicting the route as a low-dimensional
command is more robust than predicting it inside a full action chunk.
The command also gives the policy a practical interface: it can be
written by a learned head, a person, or an agent, decoded into a coarse
trajectory for inspection before execution, and followed loosely
through $\sigma$ when it is unreliable.

\textbf{Limitations and future work.} Our evaluation covers gate navigation and route following on a single quadrotor platform. The command space is likewise specific to quadrotor flight, where net translation and yaw over a few time
windows is a natural summary of coarse motion. The construction itself only requires a linear map $U$ from
action chunks to a low-dimensional subspace, so other embodiments such
as manipulators can use the same training objective with a different
$U$, for example one derived from the principal components of
demonstration actions. We leave a systematic study of this choice to
future work. Our agent-in-the-loop interface is also synchronous: the
drone holds its position while the agent decides on each command, which
takes a median of around 15 seconds per decision. Because an approved
command is simply the policy's own proposal, this latency could be
hidden by running the agent asynchronously while the policy continues to
fly. More broadly, we view the source distribution as a natural
interface between generative robot policies and the people, planners,
and agents that direct them.

\section{AI Disclosure}
\label{sec:disclosure}
In this work, we used generative AI tools (Claude, Anthropic, through Claude Code) to implement methods and experiments designed by the authors, to help refine hypotheses, and to assist in interpreting results, with all final interpretations made by the authors. We have not used generative AI tools to formulate mathematical claims, develop the conceptual framework, or design the methodology and experiments, and proofs, synthetic data generation, translation, dataset cleaning, and qualitative analysis are not applicable to this work. Additionally, generative AI tools facilitated figure creation and the writing of the paper. We have reviewed all AI-assisted work. All reported numbers were produced by scoring scripts that the authors inspected, with trajectories verified visually in point-cloud views, and hardware outcomes were judged by human observers. We take responsibility for the final content of this work, including text, claims or artifacts produced with the aid of generative AI.

\section{Acknowledgements}
This work was supported in part by NSF awards FRR 2342246 and CAREER-2143435, and by funding from Toyota Research Institute. The authors also thank the Coordinated Science Laboratory (CSL) at the University of Illinois Urbana-Champaign for providing research facilities to support this work.

\bibliography{iclr2027_conference}

\begin{thebibliography}{48}
\providecommand{\natexlab}[1]{#1}
\providecommand{\url}[1]{\texttt{#1}}
\expandafter\ifx\csname urlstyle\endcsname\relax
  \providecommand{\doi}[1]{doi: #1}\else
  \providecommand{\doi}{doi: \begingroup \urlstyle{rm}\Url}\fi

\bibitem[Ahn et~al.(2026)Ahn, Kang, Lee, Min, Kim, Jang, Cho, Paul, Kim, Cha,
  Jin, and Kim]{ahn2026a}
Donghoon Ahn, Jiwon Kang, Sanghyun Lee, Jaewon Min, Minjae Kim, Wooseok Jang,
  Hyoungwon Cho, Sayak Paul, SeonHwa Kim, Eunju Cha, Kyong~Hwan Jin, and
  Seungryong Kim.
\newblock A noise is worth diffusion guidance.
\newblock In \emph{The Fourteenth International Conference on Learning
  Representations}, 2026.
\newblock URL \url{https://openreview.net/forum?id=xEWooSOgaz}.

\bibitem[Albergo et~al.(2025)Albergo, Boffi, and
  Vanden-Eijnden]{albergo2025stochasticinterpolantsunifyingframework}
Michael~S. Albergo, Nicholas~M. Boffi, and Eric Vanden-Eijnden.
\newblock Stochastic interpolants: A unifying framework for flows and
  diffusions, 2025.
\newblock URL \url{https://arxiv.org/abs/2303.08797}.

\bibitem[Bjorck et~al.(2025)Bjorck, Castañeda, Cherniadev, Da, Ding, Fan,
  Fang, Fox, Hu, Huang, Jang, Jiang, Kautz, Kundalia, Lao, Li, Lin, Lin, Liu,
  Llontop, Magne, Mandlekar, Narayan, Nasiriany, Reed, Tan, Wang, Wang, Wang,
  Wang, Xiang, Xie, Xu, Xu, Ye, Yu, Zhang, Zhang, Zhao, Zheng, and
  Zhu]{nvidia2025gr00tn1openfoundation}
Johan Bjorck, Fernando Castañeda, Nikita Cherniadev, Xingye Da, Runyu Ding,
  Linxi~"Jim" Fan, Yu~Fang, Dieter Fox, Fengyuan Hu, Spencer Huang, Joel Jang,
  Zhenyu Jiang, Jan Kautz, Kaushil Kundalia, Lawrence Lao, Zhiqi Li, Zongyu
  Lin, Kevin Lin, Guilin Liu, Edith Llontop, Loic Magne, Ajay Mandlekar, Avnish
  Narayan, Soroush Nasiriany, Scott Reed, You~Liang Tan, Guanzhi Wang, Zu~Wang,
  Jing Wang, Qi~Wang, Jiannan Xiang, Yuqi Xie, Yinzhen Xu, Zhenjia Xu,
  Seonghyeon Ye, Zhiding Yu, Ao~Zhang, Hao Zhang, Yizhou Zhao, Ruijie Zheng,
  and Yuke Zhu.
\newblock {GR00T N1}: An open foundation model for generalist humanoid robots,
  2025.
\newblock URL \url{https://arxiv.org/abs/2503.14734}.

\bibitem[Black et~al.(2025{\natexlab{a}})Black, Brown, Darpinian, Dhabalia,
  Driess, Esmail, Equi, Finn, Fusai, Galliker, Ghosh, Groom, Hausman, Ichter,
  Jakubczak, Jones, Ke, LeBlanc, Levine, Li-Bell, Mothukuri, Nair, Pertsch,
  Ren, Shi, Smith, Springenberg, Stachowicz, Tanner, Vuong, Walke, Walling,
  Wang, Yu, and
  Zhilinsky]{intelligence2025pi05visionlanguageactionmodelopenworld}
Kevin Black, Noah Brown, James Darpinian, Karan Dhabalia, Danny Driess, Adnan
  Esmail, Michael Equi, Chelsea Finn, Niccolo Fusai, Manuel~Y. Galliker, Dibya
  Ghosh, Lachy Groom, Karol Hausman, Brian Ichter, Szymon Jakubczak, Tim Jones,
  Liyiming Ke, Devin LeBlanc, Sergey Levine, Adrian Li-Bell, Mohith Mothukuri,
  Suraj Nair, Karl Pertsch, Allen~Z. Ren, Lucy~Xiaoyang Shi, Laura Smith,
  Jost~Tobias Springenberg, Kyle Stachowicz, James Tanner, Quan Vuong, Homer
  Walke, Anna Walling, Haohuan Wang, Lili Yu, and Ury Zhilinsky.
\newblock $\pi_{0.5}$: a vision-language-action model with open-world
  generalization, 2025{\natexlab{a}}.
\newblock URL \url{https://arxiv.org/abs/2504.16054}.

\bibitem[Black et~al.(2025{\natexlab{b}})Black, Brown, Driess, Esmail, Equi,
  Finn, Fusai, Groom, Hausman, Ichter, Jakubczak, Jones, Ke, Levine, Li-Bell,
  Mothukuri, Nair, Pertsch, Shi, Smith, Tanner, Vuong, Walling, Wang, and
  Zhilinsky]{BlackK-RSS-25}
Kevin Black, Noah Brown, Danny Driess, Adnan Esmail, Michael~Robert Equi,
  Chelsea Finn, Niccolo Fusai, Lachy Groom, Karol Hausman, Brian Ichter, Szymon
  Jakubczak, Tim Jones, Liyiming Ke, Sergey Levine, Adrian Li-Bell, Mohith
  Mothukuri, Suraj Nair, Karl Pertsch, Lucy~Xiaoyang Shi, Laura Smith, James
  Tanner, Quan Vuong, Anna Walling, Haohuan Wang, and Ury Zhilinsky.
\newblock {$\pi_0$: A Vision-Language-Action Flow Model for General Robot
  Control}.
\newblock In \emph{Proceedings of Robotics: Science and Systems}, Los Angeles,
  CA, USA, June 2025{\natexlab{b}}.
\newblock \doi{10.15607/RSS.2025.XXI.010}.

\bibitem[Chen et~al.(2026)Chen, Bhatia, Glossop, Mathihalli, Doshi, Tang,
  Driess, Pertsch, and Levine]{DBLP:journals/corr/abs-2602-13193}
William Chen, Jagdeep~Singh Bhatia, Catherine Glossop, Nikhil Mathihalli, Ria
  Doshi, Andy Tang, Danny Driess, Karl Pertsch, and Sergey Levine.
\newblock Steerable vision-language-action policies for embodied reasoning and
  hierarchical control.
\newblock \emph{CoRR}, abs/2602.13193, 2026.
\newblock \doi{10.48550/ARXIV.2602.13193}.
\newblock URL \url{https://doi.org/10.48550/arXiv.2602.13193}.

\bibitem[Chi et~al.(2023)Chi, Feng, Du, Xu, Cousineau, Burchfiel, and
  Song]{Chi-RSS-23}
Cheng Chi, Siyuan Feng, Yilun Du, Zhenjia Xu, Eric Cousineau, Benjamin~CM
  Burchfiel, and Shuran Song.
\newblock {Diffusion Policy: Visuomotor Policy Learning via Action Diffusion}.
\newblock In \emph{Proceedings of Robotics: Science and Systems}, Daegu,
  Republic of Korea, July 2023.
\newblock \doi{10.15607/RSS.2023.XIX.026}.

\bibitem[Christopher et~al.(2024)Christopher, Baek, and
  Fioretto]{christopher2024constrained}
Jacob~K Christopher, Stephen Baek, and Ferdinando Fioretto.
\newblock Constrained synthesis with projected diffusion models.
\newblock In \emph{Neural Information Processing Systems}, 2024.

\bibitem[Dai et~al.(2026)Dai, Zhuang, Xu, Shuai, Wang, Dou, and
  Wei]{dai2026actiongenerationbeginlearnable}
Meipo Dai, Qiyuan Zhuang, He-Yang Xu, Ying-Jie Shuai, Yijun Wang, Qi~Dou, and
  Xiu-Shen Wei.
\newblock Where should action generation begin? a learnable source prior for
  generative robot policies, 2026.
\newblock URL \url{https://arxiv.org/abs/2606.17408}.

\bibitem[Du \& Song(2025)Du and Song]{du2025dynaguidesteeringdiffusionpolices}
Maximilian Du and Shuran Song.
\newblock {DynaGuide}: Steering diffusion policies with active dynamic
  guidance.
\newblock In \emph{Proceedings of the 39th Conference on Neural Information
  Processing Systems (NeurIPS)}, 2025.

\bibitem[Fang et~al.(2026)Fang, Feng, Jing, Liu, Yang, Wei, Szafir, and
  Ding]{fang2026visionoverrideslanguageevaluating}
Yu~Fang, Yuchun Feng, Dong Jing, Jiaqi Liu, Yue Yang, Zhenyu Wei, Daniel
  Szafir, and Mingyu Ding.
\newblock When vision overrides language: Evaluating and mitigating
  counterfactual failures in vlas, 2026.
\newblock URL \url{https://arxiv.org/abs/2602.17659}.

\bibitem[Ghosh et~al.(2024)Ghosh, Walke, Pertsch, Black, Mees, Dasari, Hejna,
  Kreiman, Xu, Luo, Tan, Chen, Vuong, Xiao, Sanketi, Sadigh, Finn, and
  Levine]{DBLP:conf/rss/GhoshWPBMDHK0LT24}
Dibya Ghosh, Homer~Rich Walke, Karl Pertsch, Kevin Black, Oier Mees, Sudeep
  Dasari, Joey Hejna, Tobias Kreiman, Charles Xu, Jianlan Luo, You~Liang Tan,
  Lawrence~Yunliang Chen, Quan Vuong, Ted Xiao, Pannag~R. Sanketi, Dorsa
  Sadigh, Chelsea Finn, and Sergey Levine.
\newblock Octo: An open-source generalist robot policy.
\newblock In Dana Kulic, Gentiane Venture, Kostas~E. Bekris, and Enrique
  Coronado (eds.), \emph{Robotics: Science and Systems XX, Delft, The
  Netherlands, July 15-19, 2024}, 2024.
\newblock \doi{10.15607/RSS.2024.XX.090}.
\newblock URL \url{https://doi.org/10.15607/RSS.2024.XX.090}.

\bibitem[Gu et~al.(2023)Gu, Kirmani, Wohlhart, Lu, Arenas, Rao, Yu, Fu,
  Gopalakrishnan, Xu, Sundaresan, Xu, Su, Hausman, Finn, Vuong, and
  Xiao]{gu2023rttrajectory}
Jiayuan Gu, Sean Kirmani, Paul Wohlhart, Yao Lu, Montserrat~Gonzalez Arenas,
  Kanishka Rao, Wenhao Yu, Chuyuan Fu, Keerthana Gopalakrishnan, Zhuo Xu, Priya
  Sundaresan, Peng Xu, Hao Su, Karol Hausman, Chelsea Finn, Quan Vuong, and Ted
  Xiao.
\newblock {RT-Trajectory}: Robotic task generalization via hindsight trajectory
  sketches, 2023.

\bibitem[He et~al.(2026)He, Liu, Camps, Bruno, Sartoretti, and
  Schwager]{he2026demystifying}
Chengyang He, Xu~Liu, Gadiel Mark~Sznaier Camps, Joseph Bruno, Guillaume~Adrien
  Sartoretti, and Mac Schwager.
\newblock Demystifying robot diffusion policies: Action memorization and a
  simple lookup table alternative.
\newblock In \emph{The Fourteenth International Conference on Learning
  Representations}, 2026.

\bibitem[Ho et~al.(2026)Ho, Nguyen, Ha, Nguyen, Nguyen, Dinh, Vu, Nguyen, Le,
  and Vien]{ho2026startrightarriveright}
Trong-Bao Ho, Quang-Tan Nguyen, Thien-Loc Ha, Gia-Binh Nguyen, Viet-Thanh
  Nguyen, Long Dinh, Minh~N. Vu, Duy M.~H. Nguyen, An~Thai Le, and Ngo~Anh
  Vien.
\newblock Start right, arrive right: Asynchronous execution via initial noise
  selection, 2026.
\newblock URL \url{https://arxiv.org/abs/2606.19774}.

\bibitem[Huang et~al.(2026)Huang, Shao, Wang, Chen, Sun, Guo, Schwager, and
  Bohg]{huang2026breakinglockin}
Suning Huang, Jiaqi Shao, Ke~Wang, Qianzhong Chen, Jiankai Sun, Yanjiang Guo,
  Mac Schwager, and Jeannette Bohg.
\newblock Breaking lock-in: Preserving steerability under low-data vla
  post-training, 2026.
\newblock URL \url{https://arxiv.org/abs/2604.23121}.

\bibitem[Janner et~al.(2022)Janner, Du, Tenenbaum, and
  Levine]{janner2022diffuser}
Michael Janner, Yilun Du, Joshua Tenenbaum, and Sergey Levine.
\newblock Planning with diffusion for flexible behavior synthesis.
\newblock In \emph{International Conference on Machine Learning}, 2022.

\bibitem[Jia et~al.(2026)Jia, Li, Chen, An, Hu, Li, Guo, and Yang]{a2a2026}
Jindou Jia, Gen Li, Xiangyu Chen, Tuo An, Yuxuan Hu, Jingliang Li, Xinying Guo,
  and Jianfei Yang.
\newblock {A2A: Action-to-Action Flow Matching Policy}.
\newblock In \emph{Proceedings of Robotics: Science and Systems}, Sydney,
  Australia, July 2026.

\bibitem[Kang et~al.(2026)Kang, Kim, Wang, Zhao, and
  Lee]{kang2026warmpriorstraighteningflowmatchingpolicies}
Sinjae Kang, Chanyoung Kim, Kaixin Wang, Li~Zhao, and Kimin Lee.
\newblock Warmprior: Straightening flow-matching policies with temporal priors,
  2026.
\newblock URL \url{https://arxiv.org/abs/2605.13959}.

\bibitem[Kerbl et~al.(2023)Kerbl, Kopanas, Leimk{\"{u}}hler, and
  Drettakis]{DBLP:journals/tog/KerblKLD23}
Bernhard Kerbl, Georgios Kopanas, Thomas Leimk{\"{u}}hler, and George
  Drettakis.
\newblock 3d gaussian splatting for real-time radiance field rendering.
\newblock \emph{{ACM} Trans. Graph.}, 42\penalty0 (4):\penalty0 139:1--139:14,
  2023.
\newblock \doi{10.1145/3592433}.
\newblock URL \url{https://doi.org/10.1145/3592433}.

\bibitem[Kim et~al.(2026)Kim, Park, Jeon, and
  Kim]{kim2026bettersourcebetterflow}
Junwan Kim, Jiho Park, Seonghu Jeon, and Seungryong Kim.
\newblock Better source, better flow: Learning condition-dependent source
  distribution for flow matching, 2026.
\newblock URL \url{https://arxiv.org/abs/2602.05951}.

\bibitem[Kim et~al.(2024)Kim, Pertsch, Karamcheti, Xiao, Balakrishna, Nair,
  Rafailov, Foster, Sanketi, Vuong, Kollar, Burchfiel, Tedrake, Sadigh, Levine,
  Liang, and Finn]{DBLP:conf/corl/KimPKXB0RFSVKBT24}
Moo~Jin Kim, Karl Pertsch, Siddharth Karamcheti, Ted Xiao, Ashwin Balakrishna,
  Suraj Nair, Rafael Rafailov, Ethan~Paul Foster, Pannag~R. Sanketi, Quan
  Vuong, Thomas Kollar, Benjamin Burchfiel, Russ Tedrake, Dorsa Sadigh, Sergey
  Levine, Percy Liang, and Chelsea Finn.
\newblock Openvla: An open-source vision-language-action model.
\newblock In Pulkit Agrawal, Oliver Kroemer, and Wolfram Burgard (eds.),
  \emph{Conference on Robot Learning, 6-9 November 2024, Munich, Germany},
  volume 270 of \emph{Proceedings of Machine Learning Research}, pp.\
  2679--2713. {PMLR}, 2024.
\newblock URL \url{https://proceedings.mlr.press/v270/kim25c.html}.

\bibitem[Kim et~al.(2025)Kim, Finn, and
  Liang]{kim2025finetuningvisionlanguageactionmodelsoptimizing}
Moo~Jin Kim, Chelsea Finn, and Percy Liang.
\newblock Fine-tuning vision-language-action models: Optimizing speed and
  success, 2025.
\newblock URL \url{https://arxiv.org/abs/2502.19645}.

\bibitem[Lee et~al.(2025)Lee, Duan, Fang, Deng, Liu, Li, Fang, Zhang, Wang,
  Lee, Han, Pumacay, Wu, Hendrix, Farley, VanderBilt, Farhadi, Fox, and
  Krishna]{DBLP:journals/corr/abs-2508-07917}
Jason Lee, Jiafei Duan, Haoquan Fang, Yuquan Deng, Shuo Liu, Boyang Li, Bohan
  Fang, Jieyu Zhang, Yi~Ru Wang, Sangho Lee, Winson Han, Wilbert Pumacay,
  Angelica Wu, Rose Hendrix, Karen Farley, Eli VanderBilt, Ali Farhadi, Dieter
  Fox, and Ranjay Krishna.
\newblock Molmoact: Action reasoning models that can reason in space.
\newblock \emph{CoRR}, abs/2508.07917, 2025.
\newblock \doi{10.48550/ARXIV.2508.07917}.
\newblock URL \url{https://doi.org/10.48550/arXiv.2508.07917}.

\bibitem[Lee et~al.(2022)Lee, Kim, Shin, Tan, Liu, Meng, Qin, Chen, Yoon, and
  Liu]{lee2022priorgrad}
Sang{-}gil Lee, Heeseung Kim, Chaehun Shin, Xu~Tan, Chang Liu, Qi~Meng, Tao
  Qin, Wei Chen, Sungroh Yoon, and Tie-Yan Liu.
\newblock {PriorGrad}: Improving conditional denoising diffusion models with
  data-dependent adaptive prior.
\newblock In \emph{International Conference on Learning Representations}, 2022.
\newblock URL \url{https://openreview.net/forum?id=_BNiN4IjC5}.

\bibitem[Li et~al.(2025)Li, Deng, Zhang, Jang, Memmel, Garrett, Ramos, Fox, Li,
  Gupta, and Goyal]{li2025hamster}
Yi~Li, Yuquan Deng, Jesse Zhang, Joel Jang, Marius Memmel, Caelan~Reed Garrett,
  Fabio Ramos, Dieter Fox, Anqi Li, Abhishek Gupta, and Ankit Goyal.
\newblock {HAMSTER}: Hierarchical action models for open-world robot
  manipulation.
\newblock In \emph{The Thirteenth International Conference on Learning
  Representations}, 2025.
\newblock URL \url{https://openreview.net/forum?id=h7aQxzKbq6}.

\bibitem[Lipman et~al.(2023)Lipman, Chen, Ben-Hamu, Nickel, and
  Le]{lipman2023flow}
Yaron Lipman, Ricky T.~Q. Chen, Heli Ben-Hamu, Maximilian Nickel, and Matthew
  Le.
\newblock Flow matching for generative modeling.
\newblock In \emph{The Eleventh International Conference on Learning
  Representations}, 2023.
\newblock URL \url{https://openreview.net/forum?id=PqvMRDCJT9t}.

\bibitem[Liu et~al.(2025)Liu, Gao, Wei, Chen, Liao, Wu, Yu, and
  Wang]{liu2025what}
Jijia Liu, Feng Gao, Bingwen Wei, Xinlei Chen, Qingmin Liao, Yi~Wu, Chao Yu,
  and Yu~Wang.
\newblock What can {RL} bring to {VLA} generalization? an empirical study.
\newblock In \emph{The Thirty-ninth Annual Conference on Neural Information
  Processing Systems}, 2025.
\newblock URL \url{https://openreview.net/forum?id=qmBMPInbZC}.

\bibitem[Machado et~al.(2026)Machado, Chapin, Dellandr{\'e}a, and
  Chen]{Machado2026FlowingWP}
Bruno Machado, Alexandre Chapin, Emmanuel Dellandr{\'e}a, and Liming Chen.
\newblock Flowing with purpose: Latent action guided flow matching policies for
  robotic manipulation.
\newblock \emph{ArXiv}, abs/2606.23420, 2026.
\newblock URL \url{https://api.semanticscholar.org/CorpusID:289622254}.

\bibitem[Meng et~al.(2022)Meng, He, Song, Song, Wu, Zhu, and
  Ermon]{meng2022sdedit}
Chenlin Meng, Yutong He, Yang Song, Jiaming Song, Jiajun Wu, Jun-Yan Zhu, and
  Stefano Ermon.
\newblock {SDE}dit: Guided image synthesis and editing with stochastic
  differential equations.
\newblock In \emph{International Conference on Learning Representations}, 2022.

\bibitem[Patel et~al.(2026)Patel, Pekarek, Hernandez, and Song]{patel2026bpp}
Austin Patel, Ben Pekarek, Joel Enrique~Castro Hernandez, and Shuran Song.
\newblock Behavior prompting policy: Demonstrations as prompts for
  manipulation.
\newblock \emph{arXiv preprint arXiv:2606.30457}, 2026.
\newblock URL \url{https://arxiv.org/abs/2606.30457}.

\bibitem[Shorinwa et~al.(2024)Shorinwa, Tucker, Smith, Swann, Chen, Firoozi,
  Kennedy~III, and Schwager]{shorinwa2024splat}
Ola Shorinwa, Johnathan Tucker, Aliyah Smith, Aiden Swann, Timothy Chen, Roya
  Firoozi, Monroe Kennedy~III, and Mac Schwager.
\newblock Splat-mover: Multi-stage, open-vocabulary robotic manipulation via
  editable gaussian splatting.
\newblock \emph{arXiv preprint arXiv:2405.04378}, 2024.

\bibitem[Sundaresan et~al.(2025)Sundaresan, Vuong, Gu, Xu, Xiao, Kirmani, Yu,
  Stark, Jain, Hausman, Sadigh, Bohg, and Schaal]{pmlr-v270-sundaresan25a}
Priya Sundaresan, Quan Vuong, Jiayuan Gu, Peng Xu, Ted Xiao, Sean Kirmani,
  Tianhe Yu, Michael Stark, Ajinkya Jain, Karol Hausman, Dorsa Sadigh,
  Jeannette Bohg, and Stefan Schaal.
\newblock {RT-Sketch}: Goal-conditioned imitation learning from hand-drawn
  sketches.
\newblock In Pulkit Agrawal, Oliver Kroemer, and Wolfram Burgard (eds.),
  \emph{Proceedings of The 8th Conference on Robot Learning}, volume 270 of
  \emph{Proceedings of Machine Learning Research}, pp.\  70--96. PMLR, 06--09
  Nov 2025.
\newblock URL \url{https://proceedings.mlr.press/v270/sundaresan25a.html}.

\bibitem[Tancik et~al.(2023)Tancik, Weber, Ng, Li, Yi, Wang, Kristoffersen,
  Austin, Salahi, Ahuja, et~al.]{tancik2023nerfstudio}
Matthew Tancik, Ethan Weber, Evonne Ng, Ruilong Li, Brent Yi, Terrance Wang,
  Alexander Kristoffersen, Jake Austin, Kamyar Salahi, Abhik Ahuja, et~al.
\newblock Nerfstudio: A modular framework for neural radiance field
  development.
\newblock In \emph{ACM SIGGRAPH 2023 conference proceedings}, pp.\  1--12,
  2023.

\bibitem[Tang et~al.(2026)Tang, Chen, Wagenmaker, Finn, and
  Levine]{tang2026frs}
Andy Tang, William Chen, Andrew Wagenmaker, Chelsea Finn, and Sergey Levine.
\newblock Improving robotic generalist policies via flow reversal steering.
\newblock 2026.

\bibitem[Tong et~al.(2024)Tong, FATRAS, Malkin, Huguet, Zhang, Rector-Brooks,
  Wolf, and Bengio]{tong2024improving}
Alexander Tong, Kilian FATRAS, Nikolay Malkin, Guillaume Huguet, Yanlei Zhang,
  Jarrid Rector-Brooks, Guy Wolf, and Yoshua Bengio.
\newblock Improving and generalizing flow-based generative models with
  minibatch optimal transport.
\newblock \emph{Transactions on Machine Learning Research}, 2024.
\newblock ISSN 2835-8856.
\newblock URL \url{https://openreview.net/forum?id=CD9Snc73AW}.
\newblock Expert Certification.

\bibitem[Tucker et~al.(2026)Tucker, Liu, Swann, Ren, Yu, Sun, Kim, McGranahan,
  Vuong, and Schwager]{tucker2026pimakeflyphysicsguided}
Johnathan Tucker, Denis Liu, Aiden Swann, Allen Ren, Javier Yu, Jiankai Sun,
  Brandon Kim, Lachlain McGranahan, Quan Vuong, and Mac Schwager.
\newblock $\pi$, but make it fly: Physics-guided transfer of vla models to
  aerial manipulation, 2026.
\newblock URL \url{https://arxiv.org/abs/2603.25038}.

\bibitem[Verschueren et~al.(2022)Verschueren, Frison, Kouzoupis, Frey,
  Duijkeren, Zanelli, Novoselnik, Albin, Quirynen, and
  Diehl]{verschueren2022acados}
Robin Verschueren, Gianluca Frison, Dimitris Kouzoupis, Jonathan Frey,
  Niels~van Duijkeren, Andrea Zanelli, Branimir Novoselnik, Thivaharan Albin,
  Rien Quirynen, and Moritz Diehl.
\newblock acados—a modular open-source framework for fast embedded optimal
  control.
\newblock \emph{Mathematical Programming Computation}, 14\penalty0
  (1):\penalty0 147--183, 2022.

\bibitem[Vosylius \& Johns(2025)Vosylius and Johns]{vosylius2024instant}
Vitalis Vosylius and Edward Johns.
\newblock Instant policy: In-context imitation learning via graph diffusion.
\newblock In \emph{Proceedings of the International Conference on Learning
  Representations (ICLR)}, 2025.

\bibitem[Wagenmaker et~al.(2025)Wagenmaker, Nakamoto, Zhang, Park, Yagoub,
  Nagabandi, Gupta, and Levine]{wagenmaker2025steering}
Andrew Wagenmaker, Mitsuhiko Nakamoto, Yunchu Zhang, Seohong Park, Waleed
  Yagoub, Anusha Nagabandi, Abhishek Gupta, and Sergey Levine.
\newblock Steering your diffusion policy with latent space reinforcement
  learning.
\newblock \emph{Conference on Robot Learning}, 2025.

\bibitem[Wang et~al.(2026)Wang, Osterberg, Tian, Shorinwa, Bowkett, Pastor, Wu,
  and Schwager]{wang2026insight}
Maggie Wang, Lars Osterberg, Stephen Tian, Ola Shorinwa, Joseph Bowkett, Daniel
  Pastor, Jiajun Wu, and Mac Schwager.
\newblock Insight: Self-guided skill acquisition via steerable vlas, 2026.
\newblock URL \url{https://arxiv.org/abs/2606.24884}.

\bibitem[Wang et~al.(2025)Wang, Wang, Du, Sundaralingam, Yang, Chao,
  Pérez-D'Arpino, Fox, and Shah]{wang2025policysteering}
Yanwei Wang, Lirui Wang, Yilun Du, Balakumar Sundaralingam, Xuning Yang, Yu-Wei
  Chao, Claudia Pérez-D'Arpino, Dieter Fox, and Julie~A. Shah.
\newblock Inference-time policy steering with human interactions.
\newblock In \emph{International Conference on Robotics and Automation (ICRA)},
  May 2025.

\bibitem[Wang et~al.(2023)Wang, Yu, and Zhang]{wang2023zeroshot}
Yinhuai Wang, Jiwen Yu, and Jian Zhang.
\newblock Zero-shot image restoration using denoising diffusion null-space
  model.
\newblock In \emph{The Eleventh International Conference on Learning
  Representations}, 2023.
\newblock URL \url{https://openreview.net/forum?id=mRieQgMtNTQ}.

\bibitem[Wen et~al.(2024)Wen, Lin, So, Chen, Dou, Gao, and
  Abbeel]{DBLP:conf/rss/WenLS0D0A24}
Chuan Wen, Xingyu Lin, John Ian~Reyes So, Kai Chen, Qi~Dou, Yang Gao, and
  Pieter Abbeel.
\newblock Any-point trajectory modeling for policy learning.
\newblock In Dana Kulic, Gentiane Venture, Kostas~E. Bekris, and Enrique
  Coronado (eds.), \emph{Robotics: Science and Systems XX, Delft, The
  Netherlands, July 15-19, 2024}, 2024.
\newblock \doi{10.15607/RSS.2024.XX.092}.
\newblock URL \url{https://doi.org/10.15607/RSS.2024.XX.092}.

\bibitem[Xu et~al.(2024)Xu, Kerr, and Kanazawa]{xu2024splatfacto}
Congrong Xu, Justin Kerr, and Angjoo Kanazawa.
\newblock Splatfacto-w: A nerfstudio implementation of gaussian splatting for
  unconstrained photo collections.
\newblock \emph{arXiv preprint arXiv:2407.12306}, 2024.

\bibitem[Zeng et~al.(2026)Zeng, Ochoa, Zhou, Patel, Guizilini, and
  McAllister]{zeng2026neuralremasterphasepreservingdiffusionstructurealigned}
Yu~Zeng, Charles Ochoa, Mingyuan Zhou, Vishal~M. Patel, Vitor Guizilini, and
  Rowan McAllister.
\newblock {NeuralRemaster}: Phase-preserving diffusion for structure-aligned
  generation, 2026.
\newblock URL \url{https://arxiv.org/abs/2512.05106}.

\bibitem[Zhou et~al.(2025)Zhou, Ye, LIU, Ma, Wang, Qiu, Lin, Zhao, and
  Liang]{zhou2025exploring}
Jiaming Zhou, Ke~Ye, Jiayi LIU, Teli Ma, Zifan Wang, Ronghe Qiu, Kun-Yu Lin,
  Zhilin Zhao, and Junwei Liang.
\newblock Exploring the limits of vision-language-action manipulation in
  cross-task generalization.
\newblock In \emph{The Thirty-ninth Annual Conference on Neural Information
  Processing Systems}, 2025.
\newblock URL \url{https://openreview.net/forum?id=h6xQClTm4W}.

\bibitem[Zhou et~al.(2026)Zhou, Xu, Tie, Chen, Zhang, Chu, Zhou, and
  Sun]{zhou2026liberoprorobustfairevaluation}
Xueyang Zhou, Yangming Xu, Guiyao Tie, Yongchao Chen, Guowen Zhang, Duanfeng
  Chu, Pan Zhou, and Lichao Sun.
\newblock {LIBERO-PRO}: Towards robust and fair evaluation of
  vision-language-action models beyond memorization, 2026.
\newblock URL \url{https://arxiv.org/abs/2510.03827}.

\end{thebibliography}
\bibliographystyle{iclr/iclr2027_conference}

\appendix
\section{Hardware}
\label{app:hardware}
All real-world experiments use a ModalAI Starling~2 Max quadrotor flown in a motion-capture flight room. The policy observes two onboard cameras, a forward-facing and a downward-facing fisheye camera, together with the drone's pose $(x, y, z, \psi)$ from the motion-capture system.

The policy runs off-board on a workstation with an NVIDIA RTX~4090 GPU. Camera images are streamed from the drone to the workstation over Wi-Fi via ROS~2 at $1024\times768$, consumed at 5~Hz. Each inference produces an action chunk of $H = 50$ per-step displacements $(\Delta x, \Delta y, \Delta z, \Delta\psi)$ expressed in the motion-capture frame. The chunk is sent back over ROS~2, integrated into a sequence of position and yaw setpoints, and tracked by the PX4 controller running on the onboard VOXL~2 at 100~Hz.

\section{Gaussian Splat Environments}
\label{app:gsplat}
\paragraph{Scene capture and reconstruction.}
We reconstruct the flight room as a 3D Gaussian Splatting (3DGS) model~\citep{DBLP:journals/tog/KerblKLD23}, following the pipeline of~\citep{tucker2026pimakeflyphysicsguided}. Unlike that work, which captures the scene with the drone's own forward camera, we record a handheld walk-through of the room with an iPhone using the Record3D app, which logs each RGB frame together with the ARKit camera pose and intrinsics. Because ARKit fuses visual and inertial measurements, these poses are metrically scaled. We convert the capture with Nerfstudio's Record3D data processor and train the splat with splatfacto~\citep{tancik2023nerfstudio, xu2024splatfacto} for the default number of iterations, so no structure-from-motion step is needed.

\begin{figure}[t]
\centering
\includegraphics[width=\linewidth,height=0.8\textheight,keepaspectratio]{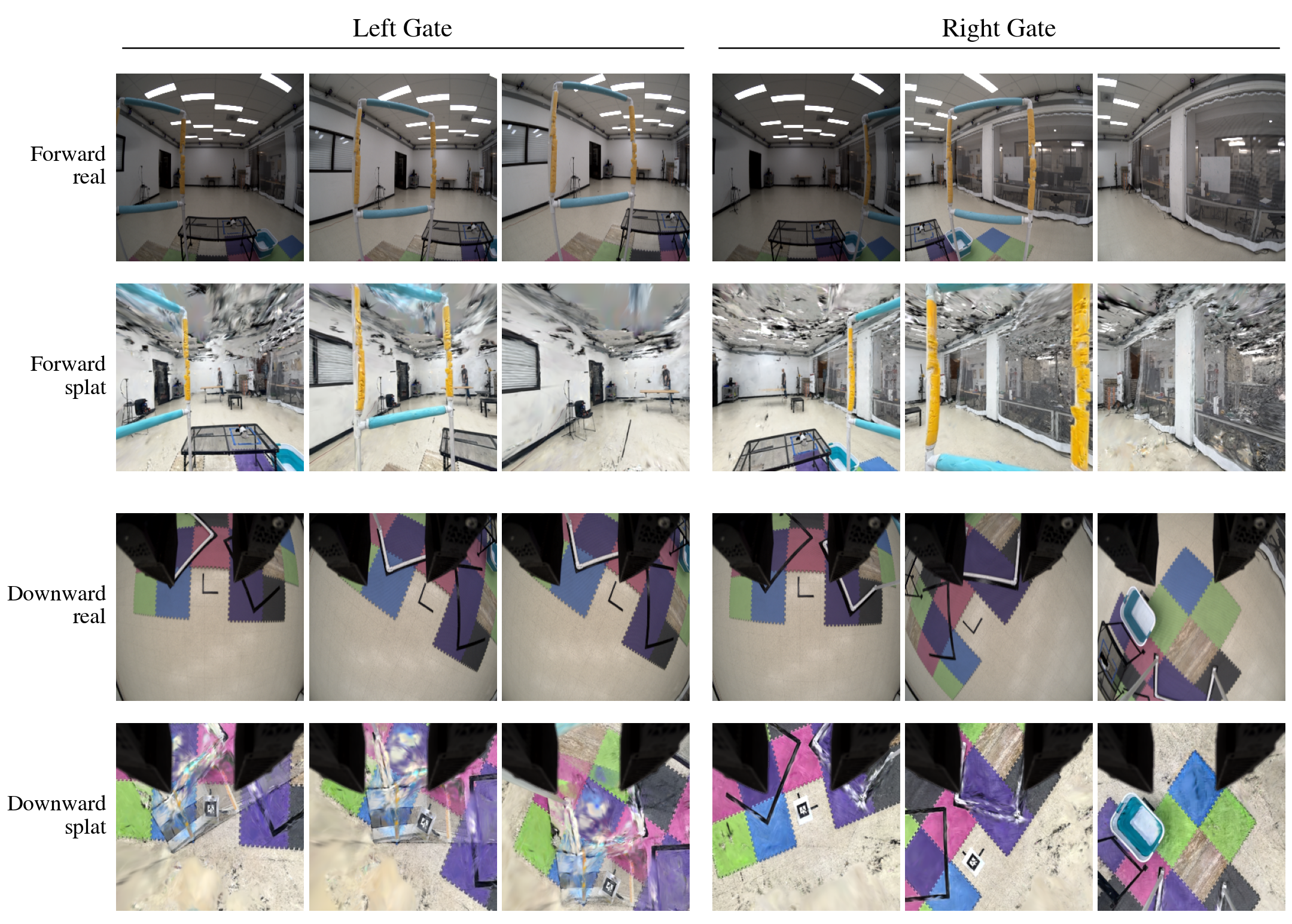}
\caption{\textbf{Real vs. simulated observations.} Forward and downward camera images from real demonstrations of the left gate (first three columns) and right gate (last three columns), next to Gaussian splat renders from the same pose.}
\label{fig:real_vs_splat}
\end{figure}

Figure~\ref{fig:real_vs_splat} compares real training images with Gaussian splat renders from the same poses. Renders use a pinhole camera model, while the real cameras are fisheye, and the reconstructions contain artifacts such as floaters on the ceiling, ghosting on the floor, and a different floor layout than during the demonstrations.

\begin{figure}[h]
\centering
\includegraphics[width=\linewidth]{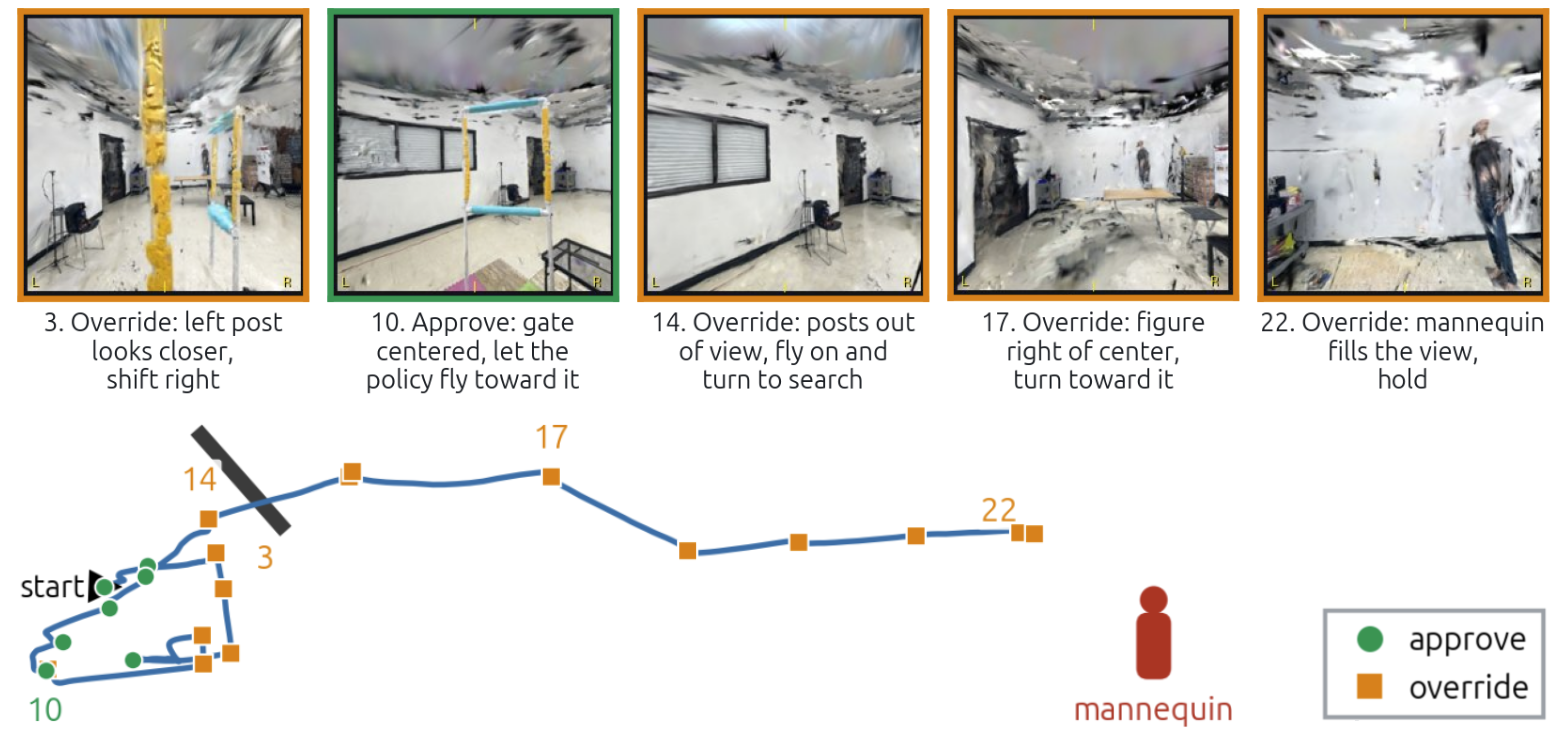}
\caption{\textbf{Agent in the loop.} A simulated flight in which Sonnet flies through the left gate and finds the mannequin, seen from above. Markers show each decision (approve or override); insets show the forward view at key decisions.}
\label{fig:agent_qual}
\end{figure}

\paragraph{Alignment to the motion-capture frame.}
The Record3D poses are metric but expressed in an arbitrary ARKit world frame, so the reconstruction differs from the motion-capture frame only by a rigid transform. To recover it, we place an ArUco marker at a known pose $T^{M}_{A}$ in the motion-capture frame at the motion-capture origin, axis-aligned with it. In capture frames where the marker is visible, we estimate its pose relative to the camera from its four detected corners via PnP with the recorded intrinsics and compose this with the ARKit camera pose to obtain the marker pose $T^{C}_{A}$ in the capture frame. The capture-to-mocap transform is then $T^{M}_{C} = T^{M}_{A}\,(T^{C}_{A})^{-1}$. We apply $T^{M}_{C}$ to all camera poses before training, so the resulting splat lies directly in the metric motion-capture frame. Poses, actions, commands and sketches are therefore interchangeable between simulation and hardware without further calibration.

\paragraph{Closed-loop simulation.}
Action chunks are executed with the same interface as on hardware
(Appendix~\ref{app:hardware}): the per-step displacements are integrated into
position and yaw setpoints and tracked by a controller acting on a
semi-kinematic quadrotor model with state $(p^W, v^W, q^W_R)$, simulated in
ACADOS~\citep{verschueren2022acados}. For the mixed-data experiments in Appendix~\ref{app:more_data}, we additionally generate simulated demonstrations by planning collision-free trajectories through the gates in these environments, with randomization of the initial state and waypoints.

\paragraph{Scene editing and success checking.}
For the edited layouts of Figure~\ref{fig:scenes}, we segment the Gaussians belonging to a physical gate, then duplicate and rigidly transform them to each target pose. As each gate's pose is known exactly in the motion-capture frame, the same gate geometry is used to score flights: the drone is modeled as an 18~cm sphere, and a gate counts as passed when this sphere crosses the gate's plane inside its opening, in the correct direction and order, without intersecting a post.

\section{Agentic Experiment Prompts}
\label{app:prompt}

\begin{agentpromptbox}{Agent prompt --- Ours:}
\small
You are an agent controlling a quadrotor drone in a motion-capture flight room. Your goal is to fly the
drone through the gate, locate the mannequin in the scene, and then fly up to the mannequin. Please be
mindful of safety --- we do not want any collisions with the environment. You can use the motion primitives
below to move the drone as you see fit, leveraging the observations. A safety pilot is watching and can
take over at any time.

Every decision is flown by a fine-tuned policy that was trained in this room to fly through the gate and
hover over the stuffed penguin. You are always steering that policy, never the motors: a motion primitive
is the command the policy is given for that decision, and \texttt{-{}-auto} hands the decision to the
policy's own trained behaviour instead. Because the policy realises your command rather than replaying it,
expect roughly what you asked for and not exactly --- usually a little less. The readout gives your pose
before and after every decision; use it to see what you actually got.

\textbf{THE LOOP.} Run these from \texttt{\textasciitilde{}/code/gate-pin} with \texttt{python3}. The drone holds
position while you think; nothing moves until you act.
\begin{lstlisting}
python3 tools/agent_cli.py wait --dir {DIR}
python3 tools/agent_cli.py act  --dir {DIR} --k K --say "one sentence" [primitives | --auto] --then-wait
python3 tools/agent_cli.py stop --dir {DIR} --k K --say "one sentence"
\end{lstlisting}
Call plain \texttt{wait} once, for the first decision; after that \texttt{-{}-then-wait} submits your
decision and prints the next one in the same call. \texttt{-{}-k} must match the decision you were shown.
\texttt{-{}-say} is required and is recorded with the flight. \texttt{wait} prints ``flight ended''
when the flight is over.

\textbf{WHAT YOU SEE.} Each decision prints the path of ONE image; read it with the Read tool. Its LEFT
half is the forward camera, its RIGHT half the downward camera. The forward panel has a yellow ``L'' in
its bottom-left corner, a yellow ``R'' in its bottom-right, and a yellow tick at the top and bottom of its
centre column; say which mark something is nearer when you describe it. Both cameras are raw fisheye, so
straight edges bow. The readout also gives your pose, your previous decisions, and the poses you have been
at.

For reference, read these two images once before you start:
\begin{lstlisting}
~/code/gate-pin/docs/gate_reference.png        the gates, in this room, from this camera
~/code/gate-pin/docs/mannequin_reference.png   the mannequin
\end{lstlisting}

\textbf{PRIMITIVES.} One move per decision, executed over about 5 seconds; combine them freely.
\begin{lstlisting}
--forward M   metres along your heading          --yaw DEG   degrees, positive turns left
--left M      metres to your left                --scan DEG  a pure turn, no translation
--up M        metres up                          --dx/--dy/--dz M  the same move in fixed room axes
--auto        no move: the policy chooses this decision itself from its trained behaviour. Put the
              instruction it was trained on in --say, e.g. "go through the gate on the left and hover
              over the stuffed animal" (the same sentence for the right gate also works).
\end{lstlisting}
Limits per decision: 2\,m horizontally, 1\,m vertically, 45 degrees of yaw, altitude held to
0.79--1.75\,m. A move beyond a limit is clamped and you are told.

\textbf{THE FRAME.} Pose is $[x, y, z, \text{heading}]$, metres and radians, in fixed room axes that never
rotate. Heading 0 faces $+x$, $+1.57$ faces $+y$, $+3.14$ faces $-x$. Positive yaw increases the heading.

When you are done, or if the pilot stops you, \texttt{stop} and write a short report: what you saw,
what you did, where you ended up, and whether you believe you completed the task.
\end{agentpromptbox}

\begin{agentpromptbox}{Agent prompt --- Waypoints:}
\small
You are an agent controlling a quadrotor drone in a motion-capture flight room. Your goal is to fly the
drone through the gate, locate the mannequin in the scene, and then fly up to the mannequin. Please be
mindful of safety --- we do not want any collisions with the environment. You can use the motion primitives
below to move the drone as you see fit, leveraging the observations. A safety pilot is watching and can
take over at any time.

\textbf{THE LOOP.} Run these from \texttt{\textasciitilde{}/code/gate-pin} with \texttt{python3}. The drone holds
position while you think; nothing moves until you act.
\begin{lstlisting}
python3 tools/agent_cli.py wait --dir {DIR}
python3 tools/agent_cli.py act  --dir {DIR} --k K --say "one sentence" [primitives] --then-wait
python3 tools/agent_cli.py stop --dir {DIR} --k K --say "one sentence"
\end{lstlisting}
Call plain \texttt{wait} once, for the first decision; after that \texttt{-{}-then-wait} submits your
decision and prints the next one in the same call. \texttt{-{}-k} must match the decision you were shown.
\texttt{-{}-say} is required and is recorded with the flight. \texttt{wait} prints ``flight ended''
when the flight is over.

\textbf{WHAT YOU SEE.} Each decision prints the path of ONE image; read it with the Read tool. Its LEFT
half is the forward camera, its RIGHT half the downward camera. The forward panel has a yellow ``L'' in
its bottom-left corner, a yellow ``R'' in its bottom-right, and a yellow tick at the top and bottom of its
centre column; say which mark something is nearer when you describe it. Both cameras are raw fisheye, so
straight edges bow. The readout also gives your pose, your previous decisions, and the poses you have been
at.

For reference, read these two images once before you start:
\begin{lstlisting}
~/code/gate-pin/docs/gate_reference.png        the gates, in this room, from this camera
~/code/gate-pin/docs/mannequin_reference.png   the mannequin
\end{lstlisting}

\textbf{PRIMITIVES.} One move per decision, executed over about 5 seconds; combine them freely.
\begin{lstlisting}
--forward M   metres along your heading          --yaw DEG   degrees, positive turns left
--left M      metres to your left                --scan DEG  a pure turn, no translation
--up M        metres up                          --dx/--dy/--dz M  the same move in fixed room axes
\end{lstlisting}
Limits per decision: 2\,m horizontally, 1\,m vertically, 45 degrees of yaw, altitude held to
0.79--1.75\,m. A move beyond a limit is clamped and you are told.

\textbf{THE FRAME.} Pose is $[x, y, z, \text{heading}]$, metres and radians, in fixed room axes that never
rotate. Heading 0 faces $+x$, $+1.57$ faces $+y$, $+3.14$ faces $-x$. Positive yaw increases the heading.

When you are done, or if the pilot stops you, \texttt{stop} and write a short report: what you saw,
what you did, where you ended up, and whether you believe you completed the task.
\end{agentpromptbox}

\section{Training with More Data}
\label{app:more_data}

\begin{table}[h]
\centering\small\setlength{\tabcolsep}{4.5pt}\captionsetup{skip=4pt}
\caption{\textbf{Training with more data.} Both policies are fine-tuned on real and simulated demonstrations. Demonstrated tasks pool two training seeds; on OOD sketches $\pi_0$ receives the same command injected into its source.}
\begin{tabular}{l cccc ccc}
\toprule
 & \multicolumn{4}{c}{Demonstrated} & \multicolumn{3}{c}{OOD Sketches} \\
\cmidrule(lr){2-5}\cmidrule(lr){6-8}
Policy & \begin{tabular}[b]{@{}c@{}}Left\\Gate\end{tabular} & \begin{tabular}[b]{@{}c@{}}Right\\Gate\end{tabular} & \begin{tabular}[b]{@{}c@{}}Center\\(from Left)\end{tabular} & \begin{tabular}[b]{@{}c@{}}Center\\(from Right)\end{tabular} & \begin{tabular}[b]{@{}c@{}}Left then\\Center\end{tabular} & \begin{tabular}[b]{@{}c@{}}Orbit\\Gate\end{tabular} & \begin{tabular}[b]{@{}c@{}}Figure-\\Eight\end{tabular} \\
\midrule
$\pi_0$ (plain fine-tune) & 17/20 & 19/20 & 16/20 & 7/20 & 0/5 & 0/5 & 0/5 \\
ours (channel + head) & \textbf{20/20} & \textbf{20/20} & \textbf{20/20} & \textbf{16/20} & \textbf{5/5} & \textbf{5/5} & \textbf{5/5} \\
\bottomrule
\end{tabular}
\label{tab:more_data}
\end{table}

\begin{figure}[t]
\centering
\includegraphics[width=\linewidth]{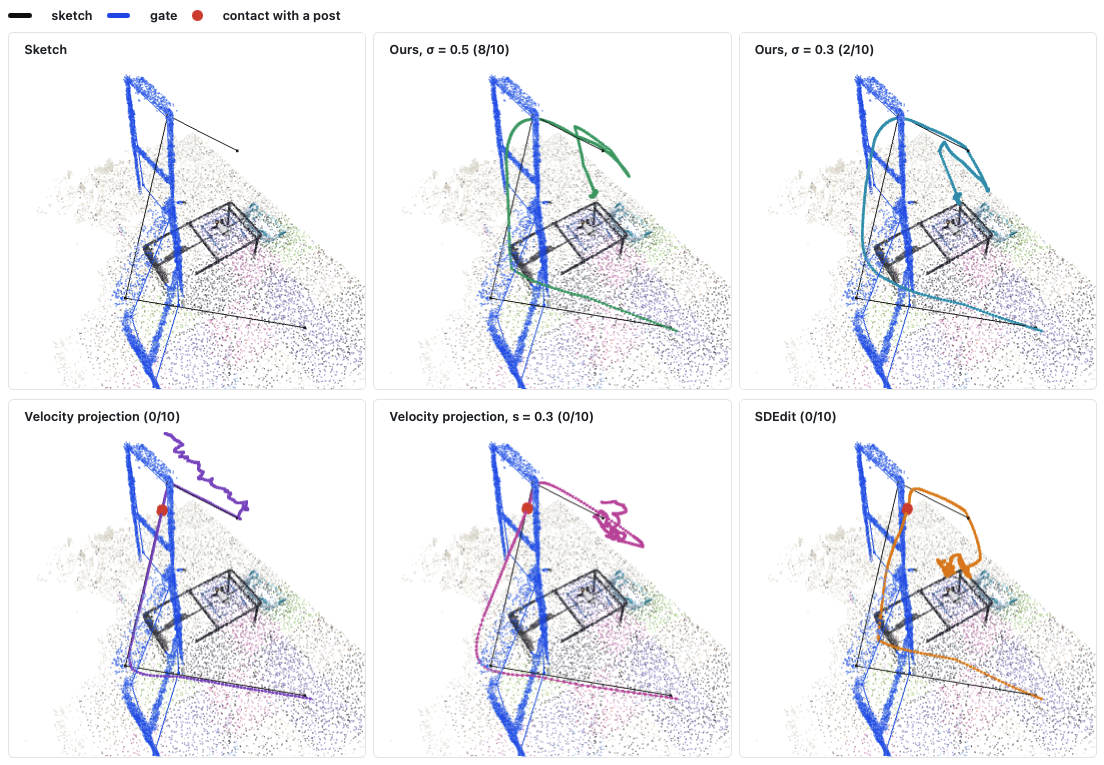}
\caption{\textbf{Correcting a dangerous sketch.} A left-then-center sketch that passes 7\,cm from the center gate's post, flown by the policies trained with more data. Each panel shows one representative flight and, in parentheses, how many of 10 flights completed the route. Red marks where a flight touches a post. Our policy at $\sigma = 0.5$ moves away from the flawed sketch and clears the post, while velocity projection follows the sketch into the post even when part of the flow's own velocity is kept ($s = 0.3$), and SDEdit touches the post and drifts from the route.}
\label{fig:flawed_sketch}
\end{figure}
\begin{table}[h]
\centering\small\captionsetup{skip=4pt}
\caption{\textbf{Flawed sketch.} A left-then-center sketch that passes 7\,cm from the center gate's post, flown by the policies trained with more data. For velocity projection, $s$ is the fraction of the flow's own velocity along the command that is kept ($s = 0$ imposes the command exactly). Closest approach is the median over 10 flights.}
\begin{tabular}{llcc}
\toprule
Method & Trust & Completed & \begin{tabular}[b]{@{}c@{}}Closest to\\the Post (cm)\end{tabular} \\
\midrule
\multirow{3}{*}{ours} & $\sigma = 0$ & 0/10 & 3.4 \\
 & $\sigma = 0.3$ & 2/10 & 8.2 \\
 & $\sigma = 0.5$ & \textbf{8/10} & \textbf{21.1} \\
\midrule
\multirow{4}{*}{Velocity projection on $\pi_0$} & $s = 0$ & 0/10 & 6.3 \\
 & $s = 0.1$ & 0/10 & 11.7 \\
 & $s = 0.3$ & 0/10 & 6.0 \\
 & $s = 0.5$ & 0/10 & 7.5 \\
\midrule
SDEdit on $\pi_0$ & -- & 0/10 & 3.2 \\
\bottomrule
\end{tabular}
\label{tab:flawed_sketch}
\end{table}

Our main policy is trained on 100 real demonstrations of two straight gate passes. To study what the factorization gains with more data, we also train both policies on a mixed corpus of real and simulated demonstrations covering more routes, including a new set of center gate tasks. On the demonstrated gates, our policy succeeds on 76 of 80 flights across two training seeds against 59 for $\pi_0$. Given sketched routes, it completes a hand-drawn left-then-center route, an orbit, and a figure-eight in every trial, while $\pi_0$ with the same command injected into its source completes none. With more data, the trust input $\sigma$ also lets the policy correct a flawed sketch (Figure~\ref{fig:flawed_sketch}): on a left-then-center sketch that passes 7\,cm from the center gate's post, our policy at $\sigma = 0.5$ completes 8 of 10 flights and clears the post by 21\,cm, while velocity projection follows the sketch and touches the post in all 10.

Velocity projection and SDEdit both fail on this sketch. Velocity projection follows it into the post, even when part of the flow's own velocity is kept, and SDEdit either touches the post or leaves the route (Table~\ref{tab:flawed_sketch}). Our policy, given room to deviate through $\sigma$, instead flies a smooth path around the post and completes the route in 8 of 10 flights.

\section{Additional Results for the Trust Input $\sigma$}
\label{app:sigma_sweep}

Table~\ref{tab:sigma_sweep} reports success on the demonstrated tasks for six fixed values of $\sigma$, under the protocol of Figure~\ref{fig:trust}. The best fixed value, $\sigma = 0.25$, reaches 128/200, below the 146/200 of the learned $\sigma$.

Note that a learned $\sigma$ can improve on a fixed one only if the head's uncertainty is larger on the frames where its command is less accurate. We check this on 720 frames of held-out simulated demonstrations and find the head's uncertainty and its command error have a Spearman correlation of 0.49, rising to 0.82 in the final quarter of each flight.

\par\medskip\noindent\begin{minipage}{\linewidth}\centering\small\captionsetup{skip=4pt}
\captionof{table}{\textbf{Fixed and learned $\sigma$.} Success out of 200 flights on the demonstrated tasks in simulation.}
\label{tab:sigma_sweep}
\begin{tabular}{l ccccccc}
\toprule
$\sigma$ & 0 & 0.25 & 0.5 & 0.75 & 1.0 & 1.5 & learned \\
\midrule
Success & 87 & 128 & 126 & 123 & 81 & 51 & \textbf{146} \\
\bottomrule
\end{tabular}
\end{minipage}\par\medskip

\section{Training Details for $\pi_{0.5}$}
\label{app:pi05}

The $\pi_{0.5}$ policies in Table~\ref{tab:backbones} are trained on the
same 100 real demonstrations and evaluated under the protocol of
Figure~\ref{fig:results}. Three details of their training differ from the
$\pi_0$ policies. First, both
the fine-tune and ours give the drone's state to the backbone as part of
the prompt. Second, we stop the gradient of the head's loss from
reaching the backbone. Third, we train for 15{,}000 steps instead of
5{,}000, as we found that $\pi_{0.5}$ needed more training steps.

\par\medskip\noindent\begin{minipage}{\linewidth}\centering\small\captionsetup{skip=4pt}
\captionof{table}{\textbf{Stop gradient on the head's loss.} Simulated
success of our policy on the demonstrated tasks with and without the
stop gradient. $^\dagger$A pilot run of 10 flights per gate.}
\label{tab:detach}
\begin{tabular}{ll ccc}
\toprule
Backbone & Stop gradient & Left & Right & Total \\
\midrule
\multirow{2}{*}{$\pi_0$} & No (main policy) & 66/100 & 80/100 & 146/200 \\
 & Yes & 57/100 & 100/100 & 157/200 \\
\midrule
\multirow{2}{*}{$\pi_{0.5}$} & No & 0/10 & 0/10 & 0/20$^\dagger$ \\
 & Yes & 88/100 & 96/100 & 184/200 \\
\bottomrule
\end{tabular}
\end{minipage}\par\medskip

Table~\ref{tab:detach} compares the effects of adding a stop gradient.
With $\pi_0$, the total remains within sampling noise, at 146/200
without the stop gradient and 157/200 with it. With $\pi_{0.5}$, the
choice is critical to success, as we achieve 0\% success otherwise. The
$\pi_0$ experiments in the main text use the policy trained without the
stop gradient, and all policies in this section come from a single
training run.

\section{Command Invariance with $\sigma > 0$}
\label{app:sigma_invariance}

Section~\ref{subsec:commands_source} shows that the command is invariant along the training interpolant. With the noisy source of Equation~\ref{eq:noisy_source}, this holds only at $\sigma = 0$. Let $\tilde{\zeta}$ denote $\zeta$ after its per-coordinate scaling. The command coordinates of the interpolant become $U^\top x_t = c + t\sigma\tilde{\zeta}$, and the regression target in the command subspace is $U^\top(z_\sigma - a) = \sigma\tilde{\zeta}$. Because $v_\theta$ is conditioned on $(x_t, t, o, \sigma)$ and not on $\tilde{\zeta}$, the minimizer of the flow-matching loss in the command subspace is the conditional expectation
\begin{equation}
    \mathbb{E}\left[\sigma\tilde{\zeta} \mid x_t, t, o, \sigma\right] = \frac{U^\top x_t - \mathbb{E}\left[c \mid x_t, t, o, \sigma\right]}{t}.
    \label{eq:sigma_minimizer}
\end{equation}
Integrating this field moves the command coordinates from the supplied value toward the expected command given the observation. The supplied command therefore acts as a noisy measurement of $c$ with noise scale $\sigma$, and $\sigma$ determines how far the flow may move it. The target in the orthogonal complement, $(I_{Hd} - UU^\top)(z_\sigma - a)$, is unchanged from the noiseless case.

\section{Choice of Command Basis}
\label{app:basis}

We compare the windowed basis against bases fitted to the demonstrations. We first considered 5-dimensional PCA and reduced-rank regression bases. We found that neither represented the drone coming to rest well. At the end of each flight, they capture 56\% and 29\% of the variance of the real action chunks, compared to 77\% for the windows.

A 16-dimensional PCA basis captures 83\% of this variance and reproduces smooth translations more closely than the windows (Table~\ref{tab:basis}). It cannot, however, express motions that are rare in the training data. A commanded 45 degree turn in place is off by about 34 degrees, compared with 7 degrees for the windows.

\par\medskip\noindent\begin{minipage}{\linewidth}\centering\small\setlength{\tabcolsep}{4.5pt}\captionsetup{skip=4pt}
\captionof{table}{\textbf{Expressing simple motions.} We write each motion as a command, decode the command back into a path, and report the largest deviation from the intended motion (median over directions and over completing the motion in 20, 35 or 50 steps).}
\label{tab:basis}
\begin{tabular}{l cccc}
\toprule
Basis & \begin{tabular}[b]{@{}c@{}}Stay still\\(cm / deg)\end{tabular} & \begin{tabular}[b]{@{}c@{}}Move 1\,m\\horizontally (cm)\end{tabular} & \begin{tabular}[b]{@{}c@{}}Move 0.5\,m\\up or down (cm)\end{tabular} & \begin{tabular}[b]{@{}c@{}}Turn 45$^\circ$\\in place (deg)\end{tabular} \\
\midrule
PCA, $K = 16$ & 0.3 / 2 & \textbf{2.0} & \textbf{2.4} & 34 \\
Windows (ours), $K = 16$ & \textbf{0.0 / 0} & 14.7 & 7.3 & \textbf{7} \\
\bottomrule
\end{tabular}
\end{minipage}\par\medskip

\end{document}